%% file: main.tex
\documentclass{article}
\usepackage{microtype}
\usepackage{graphicx}
\usepackage{subcaption}
\usepackage{booktabs}
\usepackage{xcolor}
\usepackage[hyperfootnotes=false]{hyperref}

\usepackage[preprint]{icml2027}
\usepackage{amsmath}
\usepackage{amssymb}
\usepackage{mathtools}
\usepackage{amsthm}
\usepackage[capitalize,noabbrev]{cleveref}
\theoremstyle{plain}
\newtheorem{theorem}{Theorem}[section]
\newtheorem{proposition}[theorem]{Proposition}

\theoremstyle{definition}

\theoremstyle{remark}

\newcommand{\E}{\mathbb{E}}
\newcommand{\R}{\mathbb{R}}

\DeclareMathOperator{\Var}{Var}

\icmltitlerunning{Replay Boosting}
\begin{document}
\twocolumn[
\icmltitle{Replay Boosting: Learning to Update Forecasts under Shared Shocks}
\begin{icmlauthorlist}
\icmlauthor{Zhiyan Wang}{}\qquad
\icmlauthor{Xinyi Xu}{}
\end{icmlauthorlist}
\icmlkeywords{gradient boosting, shared shocks, panel data, transfer across fields, nowcasting, Gaussian processes}
\vskip 0.3in
]
\makeatletter
\begingroup
\let\thefootnote\relax
\footnotetext{\hspace*{-\footnotesep}\Notice@String}
\global\icml@noticeprintedtrue
\endgroup
\makeatother

\hypersetup{pdftitle={Replay Boosting: Learning to Update Forecasts under Shared Shocks},pdfauthor={Zhiyan Wang, Xinyi Xu},pdfsubject={Machine learning}}
\input{body}

\input{declarations}
\bibliography{refs}
\bibliographystyle{icml2027}

\newpage
\appendix
\onecolumn
\input{app}

\end{document}

%% file: body.tex
\input{sec_abs}
\input{sec_intro}
\input{sec_problem}
\input{sec_law}

\input{sec_method}
\input{sec_exp}
\input{sec_related}
\input{sec_lim}
\input{sec_concl}

%% file: sec_abs.tex
\begin{abstract}
When outcomes arrive at different times, how much history do we need to learn from the first reports? For linear updates with a common period Gram matrix, we express the value of a starting rule in equivalent periods of data and give a matching minimax bound up to a constant under aligned Gaussian shocks. Replay boosting starts from a covariance filter, learns its errors by masking historical outcomes, and combines the correction with a tabular foundation model as periods close. On 18 panels with only 20 training periods, the filter and replay trees alone incur $5.6\%$ more squared error than TabICLv2 and $8.2\%$ more than TabPFN-3.5, motivating the use of these models as components. On 28 separate held-out panels across eight fields, replay boosting reduces pooled normalized squared error by $4.4\%$ relative to TabICLv2 and $3.6\%$ relative to TabPFN-3.5, using the same foundation predictions in each paired comparison. The gains reach $6.7\%$ and $5.6\%$, respectively, with full training histories.
\end{abstract}

%% file: sec_intro.tex
\section{Introduction}
A firm reports a fall in sales while most of its competitors have yet to file. How much should their forecasts change? A common shock could account for the news, but so could a shock specific to this firm. The same question arises when a subset of sensors reports a change in weather or a few stations report unusually heavy traffic. Early observations have two roles. They reveal part of the shock and give evidence about which rows it affects.

Learning how to use that evidence is difficult. A thousand sensors can measure today's cloud cover precisely, yet twenty days may provide only twenty independent examples of its variation from day to day. The distinction matters for how much weight to place on a rule supplied in advance. Kriging specifies a covariance and conditions on the observations. A learned update can use features of the observations \citep{rfsi} or attend to a context set \citep{tnp}. Each approach leaves a different problem to be solved from the panel's own history.

We make three contributions.
\begin{itemize}
\item \textbf{A risk calculation in units of periods.} For a linear correction, a starting coefficient at distance $\Delta$ from the target has an oracle value of $\kappa/\Delta^2$ periods, where $\kappa$ measures the variability of a period's score. We identify a Gaussian family in which the best worst-case risk is within a constant factor of the corresponding ridge risk. We also show how the value of a pooled start depends on heterogeneity across tasks.
\item \textbf{A way to learn the correction.} We replay historical periods with partial outcomes. A covariance filter gives the starting prediction. Trees learn its systematic errors, and a foundation model supplies an alternative prediction using the current observations. We estimate the coefficients of these increments as outcomes become available. The starting rule lets the method make a forecast immediately, then refine the blend as each new period closes.
\item \textbf{A paired comparison across fields.} In the main study the foundation model used on its own and inside replay boosting makes exactly the same predictions. This comparison measures the contribution of the surrounding procedure, including recalibration on completed test periods. Average error falls for both models, including against mixtures with a simpler covariance filter. A transformer neural process trained on the panel itself is competitive on long histories. Two complementary studies cover 31 further panels with different prespecified configurations.
\end{itemize}

%% file: sec_problem.tex
\section{Forecasting Within a Period}\label{sec:problem}
Let $\mathcal F_{t-}$ contain the inputs of period $t$ and the information available before any of its outcomes are revealed. Suppress $t$ in the row index and write
\begin{equation}\label{eq:model}
 y_i=f^*(x_i)+u_t(x_i)+\varepsilon_i .
\end{equation}
For this model, conditionally on $\mathcal F_{t-}$, the innovation $u_t$ is centered with covariance $k$, and the row noises are independent of it and of each other, with mean zero and variance $\sigma^2>0$. Predictable persistence can enter $f^*$ through lagged inputs. At a given forecast time we observe the outcomes of rows $A$ and predict a fixed row $i\notin A$.

\begin{proposition}[Value of early observations]\label{thm:floor}
Any $\mathcal F_{t-}$-measurable forecast has conditional mean squared error at least $\sigma^2+k(x_i,x_i)$. Suppose further that the innovation and noises are conditionally Gaussian, $f^*$ is known, and $A$ is conditionally independent of these innovations and noises given $\mathcal F_{t-}$. Let $K_{AA}$ and $k_{Ai}$ denote the corresponding covariance matrix and vector for $u_t$. The optimal conditional error after observing $y_A$ is
\[
 \sigma^2+k(x_i,x_i)
 - k_{Ai}^{\top}(K_{AA}+\sigma^2 I)^{-1}k_{Ai}.
\]
It cannot increase for nested reveal sets with the same target. For $k\equiv\tau^2$, the shock variance falls to $\tau^2/(1+|A|\tau^2/\sigma^2)$.
\end{proposition}

\begin{figure}[t]
\centering
\includegraphics[width=\columnwidth]{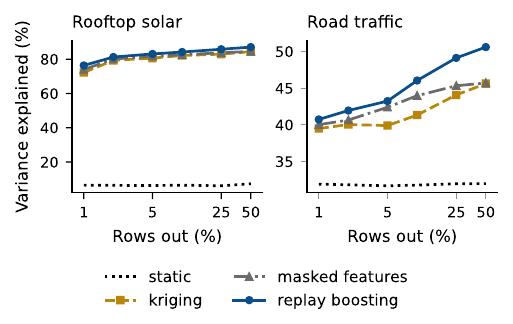}
\caption{Illustrative development panels. Variance explained on hidden rows as the share of revealed rows increases.}\label{fig:floor}
\end{figure}

Under the Gaussian assumptions, if $k_{Ai}=0$, the reports provide no gain under this model. When outcomes influence reporting order, membership in $A$ can itself be informative. The proposition then need not describe the conditional risk. \Cref{fig:floor} illustrates how the gain can differ across panels.

\paragraph{Learning from replays.}
Write $r_i=y_i-\hat f(x_i)$ for a residual relative to a static forecast. A replay reveals some historical residuals and hides the rest. Let $W$ include the target inputs, static forecast and a summary of the revealed rows, including the starting rule $m$. For square-integrable variables and unrestricted squared-error regression, the best correction is
\[
 h^*(W)=\E[r_i-m(W)\mid W].
\]
Thus $m+h^*=\E[r_i\mid W]$ for fixed information $W$. With finite samples or a restricted function class, changing $m$ changes the function that must be learned. We analyze a case in which that change has a precise interpretation.

%% file: sec_law.tex
\section{The Value of a Starting Rule}\label{sec:law}
Consider independent, identically distributed periods $s=1,\ldots,n$. Let $e_s\in\R^N$ be the vector of hidden outcomes after subtracting a static prediction, and let $\Phi_s\in\R^{N\times q}$ contain the features of the update. Assume
\[
 e_s=\Phi_s\theta+\epsilon_s,\qquad
 \E[\epsilon_s\mid\Phi_s]=0,\quad
 \operatorname{Cov}(\epsilon_s\mid\Phi_s)=\Omega_s .
\]
Define $H=\E[\Phi_s^\top\Phi_s/N]\succ0$, $\|v\|_H^2=v^\top Hv$, and the finite noise scale
\begin{equation}\label{eq:kappa}
 \kappa=\operatorname{tr}\!\left(H^{-1}
 \E[\Phi_s^\top\Omega_s\Phi_s]/N^2\right).
\end{equation}
The excess prediction risk on an independent period, relative to $\theta$, is $\E\|\hat\theta-\theta\|_H^2$. Let $c$ be fixed independently of the training periods. We condition on its value throughout the single-task calculation. Predicting with $\Phi_s c$ alone costs $\Delta^2=\|\theta-c\|_H^2$ in excess risk.

\begin{theorem}[Ridge risk with a fixed start]\label{thm:law}
Suppose $\Phi_s^\top\Phi_s/N=H$ almost surely. For $n\ge1$ and $\lambda\ge0$, minimize
$\sum_s\|e_s-\Phi_s b\|^2/N+\lambda\|b-c\|_H^2$ over $b$. The estimator has risk
$(\lambda^2\Delta^2+n\kappa)/(n+\lambda)^2$.
For $\kappa,\Delta>0$, the optimal scalar penalty and risk are
\begin{equation}\label{eq:law}
 n^*=\frac{\kappa}{\Delta^2},\qquad
 \E\|\hat\theta_{n^*}-\theta\|_H^2
 =\frac{\kappa}{n+n^*}.
\end{equation}
\end{theorem}
The risk equals that of least squares with $n+n^*$ periods, extending its risk curve to real sample sizes. Least squares using $n$ periods beats the fixed rule $c$ exactly when $n>n^*$. The penalty is an oracle choice because $\theta$ is unknown. If $\Delta=0$, keeping $c$ is optimal. If $\kappa=0$, least squares has zero excess risk. Proofs appear in \cref{app:proofs}.

\begin{theorem}[Minimax risk under aligned shocks]\label{thm:lower}
Keep the common Gram matrix, with $N\ge q\ge1$. The observable data are the designs and responses, the design distribution does not depend on $\theta$, and the conditional errors are Gaussian with
$\Omega_s=a\Phi_sH^{-1}\Phi_s^\top+\sigma^2 I$, for $a,\sigma^2>0$. For a known center $c$ and radius $R>0$, let $\mathcal R_R$ be the minimax squared $H$-risk over $\|\theta-c\|_H\le R$. Then $\kappa=q(a+\sigma^2/N)$ and
\begin{equation}\label{eq:minimax}
 \frac{0.8\,\kappa}{n+\kappa/R^2}
 \le \mathcal R_R \le
 \frac{\kappa}{n+\kappa/R^2}.
\end{equation}
\end{theorem}
The row noise averages away as $N$ grows. The shock along the feature directions does not, leaving a positive lower bound for fixed $n,q,a,R$. This is a worst-case statement within the specified family. With independent row noise alone, $\kappa=q\sigma^2/N$ and the obstruction disappears.

\paragraph{Why alignment matters.}
Take one feature with $\Phi_s^\top\Phi_s=N$. A shock of the form $\Phi_s b_s$ with $\Var(b_s)=a$ enters the estimated slope once per period. Even infinitely many rows reveal only $\theta+b_s$ in that period. Conversely, a shock orthogonal to $\Phi_s$ vanishes in $\Phi_s^\top\epsilon_s$. Thus a large marginal variance or a common reporting date alone does not imply a large $\kappa$. What matters is the variance remaining after projection onto the update features.

\paragraph{Pooling across tasks.}
Suppose $K\ge1$ source tasks have estimates $\tilde\theta_k=m+\delta_k+\eta_k$, and the target has $\theta=m+\delta$. All deviations and estimation errors are mutually independent and centered, with $\E\|\delta\|_H^2=\E\|\delta_k\|_H^2=\tau^2$ and $\E\|\eta_k\|_H^2=v$. Conditional on the target parameter, the target experiment satisfies \cref{thm:law} independently of the sources, with the same $H\succ0$ and $\kappa>0$. Define a start's value by optimizing one penalty for its expected risk across tasks.
\begin{theorem}[Value of a pooled start]\label{thm:borrow}
For $\bar c=K^{-1}\sum_k\tilde\theta_k$ the value in periods is
$\kappa/[\tau^2(1+1/K)+v/K]$, interpreted as infinite for a zero denominator. Its expected squared starting distance is smaller than that of a deterministic $c$ exactly when $\|m-c\|_H^2>(\tau^2+v)/K$.
\end{theorem}
A larger library reduces source uncertainty but cannot remove target heterogeneity. This calculation treats commensurate coefficients. Our implementation instead pools examples described by common features and measures transfer on the target panel.

\paragraph{A diagnostic on panel data.}
\input{tab/diagnostic}

%% file: tab/diagnostic.tex
We fit an eleven-feature linear rule on replayed training periods and compare fits on smaller subsets with that full-training reference (\cref{app:diagnostic}). For the filter and cross-field starts, the median ratio of observed to predicted excess error is $0.93$ over 268 panel--start--size combinations in the 28-panel study. The correlation of their logarithms is $0.951$. Both statistics meet the specified thresholds of $[2/3,3/2]$ and at least $0.9$, respectively, with one training-period exclusion described in \cref{app:main}. The 18-panel study gives $0.95$ and $0.975$ over 174 combinations. Across the 46 panels, the cross-field start has a larger estimated value than the filter on 38. The diagnostic uses training data only. We evaluate the full nonlinear method on held-out periods in \cref{sec:exp}.
\begin{figure*}[t]
\centering
\includegraphics[width=.98\textwidth]{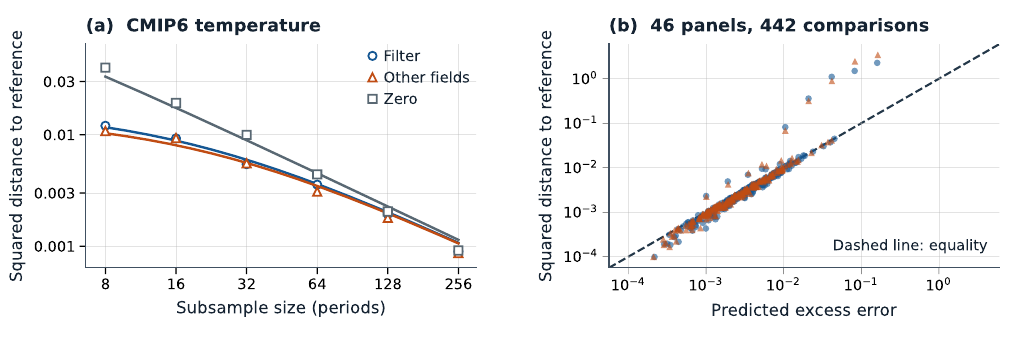}
\caption{Linear replay diagnostic on log scales. Panel (a) shows the mean squared distance to the full-training fit for three starts on the CMIP6 temperature panel. Lines use \eqref{eq:law} with full-training estimates. Panel (b) compares the filter and cross-field starts across panels and subset sizes. Each point represents a panel, starting rule and subsample size.}\label{fig:law}
\end{figure*}

%% file: sec_method.tex
\section{Replay Boosting}\label{sec:method}
\Cref{alg:replay} summarizes the procedure. The first four steps construct an update from historical periods. The last two combine it with a pretrained predictor and adjust the coefficients as outcomes arrive. All corrections below use the same residual units, with training normalizations undone at prediction time.

\paragraph{Step 1. Fit a static forecast.}
We fit LightGBM \citep{lightgbm} on the complement of each of five contiguous blocks of periods, with a gap. We use held-out errors to stop training and choose settings. For replays, $r_i=y_i-\hat f(x_i)$ uses the model that excluded the row's block from tree fitting. This retrospective construction can use later training periods. For test periods we average the block models across two seeds.

\paragraph{Step 2. Condition on the early reports.}
Write $z_i\in\R^p$ for standardized inputs that vary within periods and $g(i)$ for the series index. A covariance combining a common shock, input similarity and historical co-movement is
\begin{equation}\label{eq:cov}
 \hat k_{ij}=\lambda_0+\sum_{\ell=1}^3\lambda_\ell
 \exp\!\left(-\frac{\|z_i-z_j\|^2}{2p\,b_\ell^2}\right)
 +\lambda_4 C_{g(i),g(j)} .
\end{equation}
We estimate $C$ from products of out-of-fold residuals over shared periods, shrinking entries with little overlap. During replay this estimate excludes the target block. With observation variance $s^2$, the filter is
\begin{equation}\label{eq:filter}
 m(i,A)=\hat k_{iA}(\hat K_{AA}+s^2I)^{-1}r_A .
\end{equation}
We apply this formula both to raw residuals and to residuals divided by a learned row scale, multiplying the latter prediction by the target scale.

A storm may affect stations at similar elevations one day and stations along a coast the next. A single set of historical weights averages these patterns. To let the current observations distinguish them, we also fit an expanded covariance. For each coordinate of $Q_i$, comprising $z_i$ and the standardized static forecast, we add a slope $Q_{id}Q_{jd}$ and a kernel $\exp(-(Q_{id}-Q_{jd})^2/2)$. On the revealed rows, let $K_\lambda=\sum_k\lambda_k K_k$ include the identity kernel for observation noise. We initialize positive weights at historical estimates $\lambda^0$ and take 12 multiplicative steps targeting
\begin{equation}\label{eq:adapt}
\begin{split}
 &\log|K_\lambda|+r_A^\top K_\lambda^{-1}r_A\\
 &\qquad+\sum_k\nu_k(\log\lambda_k+\lambda_k^0/\lambda_k),
\end{split}
\end{equation}
with $\nu_k=20$ for noise and 10 otherwise. The penalty limits departures from the historical weights. The final iterate supplies the adaptive weights. The start $m_0$ averages four predictions, crossing the two scales with fixed and adaptive filters.

\begin{proposition}[Value of knowing the active directions]\label{thm:adapt}
Let $\xi_k=I_k\sqrt{\Lambda}\,\omega_k$ for $k=1,\ldots,K$, where $\Lambda>0$, $I_k$ are independent Bernoulli indicators with probability $s/K$ for $0<s\le K$, and the $\omega_k$ are independent standard normals independent of the indicators. Observe $\xi$ with independent centered Gaussian noise of variance $a=\sigma^2/|A|>0$ per coordinate, independent of the signal. Under total squared coefficient loss, the best fixed linear risk and the Bayes risk given the indicators are, respectively,
\[
 K\frac{\bar\lambda a}{\bar\lambda+a},\qquad
 s\frac{\Lambda a}{\Lambda+a},\qquad \bar\lambda=\Lambda s/K .
\]
Without the indicators, soft thresholding at $\sqrt{2a\log K}$ has risk at most
$(2\log K+1)(a+2s\Lambda a/(\Lambda+a))$.
\end{proposition}
The oracle-to-linear risk ratio is $(\bar\lambda+a)/(\Lambda+a)$. Its limit is $s/K$ at low noise and one at high noise. This oracle comparison motivates \eqref{eq:adapt} when different shocks activate different directions. We measure the gain from the fitted weights in \cref{tab:studyAparts}.

\paragraph{Step 3. Learn a correction from other fields.}
We describe a replay by 49 features $\phi_i$. These include filter predictions and uncertainties, local averages and neighbor distances, historical series similarity, residual summaries, variance shares of kernel groups and deletion diagnostics. In particular, holding the fitted weights fixed, the leave-one-out residual on a revealed row $j$ is $(Br_A)_j/B_{jj}$ for $B=K_\lambda^{-1}$. The diagnostic thus uses one inverse for all revealed rows.

For transfer, we append $\log T$ and five prediction differences relative to $m_0$ to obtain $\psi_i$, with $T$ the training length. The transferred trees see no raw task inputs. Using standardized residuals, we fit $b$ to minimize a weighted squared error on source panels $d$ at lengths $T\in L_d$,
\begin{equation}\label{eq:borrow}
 \sum_d\sum_{T\in L_d}
 \frac{\sum_{i\in J_{dT}}(r_i-m_{0i}-b(\psi_i))^2}
 {|L_d|\,|J_{dT}|\,\overline{r^2}_{dT}} .
\end{equation}
Here $J_{dT}$ is a sample of hidden replay rows, and the denominator uses their mean squared residual. We suppress a common weight multiplier. We exclude the target field entirely, then rotate each remaining field as a validation set for early stopping and average the resulting models. Target replays estimate a nonnegative multiplier $\gamma$ shrunk towards one (\cref{app:set}). With no source library we set $b=0$.

\paragraph{Step 4. Learn from the target panel.}
We sample between 800 and 2,400 masks in total. Each reveals a share drawn log-uniformly from $[0.03,0.5]$, rounded to a row count between 1 and 300. Where an ordering is available we reveal its prefix. Otherwise we sample uniformly. The target trees $h_i$ use $x_i$, the standardized static forecast, $\phi_i$ and $\gamma b_i$ to predict $r_i-m_{0i}-\gamma b_i$. With $w_T=T/(T+5)$ the update is
\begin{equation}\label{eq:forecast}
 u_i=m_{0i}+\gamma b_i+w_T h_i .
\end{equation}

\paragraph{Step 5. Add a tabular foundation model.}
The model predicts a residual $g_i$ from the revealed rows and up to 3,000 sampled historical rows. Its inputs include the static forecast and an indicator distinguishing the two sets. In the main study the model receives no covariance prediction. We reuse the exact output of the corresponding standalone baseline, either TabICLv2 \citep{tabiclv2} or TabPFN-3.5 \citep{tabpfn35}.

\paragraph{Step 6. Recalibrate after periods close.}
Define $v_i=(m_{0i},\gamma b_i,w_T h_i,g_i-u_i)^\top$ and predict $\hat f(x_i)+v_i^\top\hat\beta$. At $\beta^0=(1,1,1,1/2)^\top$ the update is $(u_i+g_i)/2$. For each closed period average $v_iv_i^\top$ and $v_i(r_i-v_i^\top\beta^0)$ over hidden rows within each reveal regime, then equally over regimes. Write $H,s$ for the means of these moments over $n$ eligible periods. When $n>0$ we use
\begin{equation}\label{eq:sizes}
 \hat\beta=\beta^0+[(n+\lambda)H+10^{-9}I]^{-1}ns .
\end{equation}
With no closed period we keep $\beta^0$. The penalty uses a stabilized diagonal estimate of coefficient variability (\cref{app:set}). This plug-in rule uses the period as the unit of shrinkage, as suggested by \cref{thm:law}.

\begin{algorithm}[t]
\caption{Replay boosting for a target panel}\label{alg:replay}
\begin{algorithmic}[1]
\STATE Fit the static predictor on time folds. Compute training residuals and fit the covariance filters.
\STATE Fit $b$ on source replays outside the target field, or set $b=0$ if transfer is omitted.
\FOR{each sampled training mask}
\STATE Compute $m_0$, $\phi$ and $b$ from the revealed rows. Store these and the hidden residuals.
\ENDFOR
\STATE Estimate $\gamma$ across periods, then fit $h$ on the remaining errors. Set $\hat\beta=\beta^0$.
\FOR{each evaluated period in chronological order}
\STATE Update $\hat\beta$ by \eqref{eq:sizes} using eligible earlier periods.
\FOR{each reveal regime}
\STATE Compute $u$ by \eqref{eq:forecast} and $g$ from the context.
\STATE Predict $\hat f(x_i)+v_i^\top\hat\beta$ for each hidden row $i$.
\ENDFOR
\STATE Retain predictions for calibration once the period is eligible and outcomes are available.
\ENDFOR
\end{algorithmic}
\end{algorithm}

%% file: sec_exp.tex
\section{Experiments}\label{sec:exp}
\paragraph{Design.}
We ask how much replay adds to an already strong predictor. The main study covers 28 held-out panels in eight fields, including nine financial panels (\cref{tab:mainpanels}). We specified the panels, method, comparisons, score and decision criteria in writing before running the evaluation. Two complementary studies examine Steps 1--4 on 18 panels (Study A) and all six steps with a separate TabPFN v2 configuration on 13 panels (Study B). We distinguish these designs and exploratory comparisons on the same panels in \cref{app:complementary,app:foundation}.

We split each panel chronologically with a gap. The two training windows use the last 20 available training periods and the full training set. They restrict model fitting. Shared preprocessing and lagged features may use a longer history. For each of up to 50 evenly spaced periods among the first 300 test periods we reveal 5\% or 25\% of rows, capped at 300. Rows are revealed in a seeded random order or in approximate release order for filings and markets with a reporting schedule. We score the remaining rows. \Cref{app:set} specifies the clocks and exceptions.

\paragraph{Estimand.}
For panel $d$, history $h$, reveal regime $a$ and method $M$, let $E_{dha}(M)$ denote the sum of squared errors on hidden rows across evaluated periods. Each pair of methods uses the common rows with finite predictions. Define
\[
 L_{dh}(M)=\sum_a \frac{E_{dha}(M)}{E_{dha}(\mathrm{static})},
 \quad \rho_{dh}=\frac{L_{dh}(\mathrm{replay})}{L_{dh}(\mathrm{rival})}.
\]
We report $100[\exp(\operatorname{mean}_d\operatorname{mean}_h\log\rho_{dh})-1]$. Negative values favor replay boosting. For individual panels and histories we resample blocks of periods. For pooled comparisons we resample fields, then panels within fields, keeping paired histories together. We report nominal 95\% intervals. A win or loss means that the interval for that panel and history lies below or above zero, respectively. A tie means that the interval includes zero and leaves the direction uncertain.

Our prespecified criterion requires an upper pooled endpoint below zero and more wins than losses across the two histories. It applies to the standalone foundation models, their calibrated mixtures with kriging, kriging alone, masked features and the neural process. GPBoost uses 20 periods only. The finance subset has three specified contrasts, against kriging and the two standalone models. All these predictive comparisons meet the criterion (\cref{tab:main}). The intervals are pointwise. We use single-window results and ablations to interpret the pooled effects.

\begin{table*}[t]
\caption{Main study. Percentage change in normalized squared error relative to each rival, with 95\% intervals. Both histories contribute equally to the pooled log ratio. Wins, ties and losses (w/t/l) count panel--history pairs. Dashes indicate unavailable comparisons. $^\circ$Supplementary comparison using the zeroed-component sensitivity analysis in \cref{app:main}.}\label{tab:main}
\centering\footnotesize\setlength{\tabcolsep}{2.5pt}
\input{tab/main_results}
\end{table*}
\begin{figure*}[t]
\centering
\includegraphics[width=\textwidth]{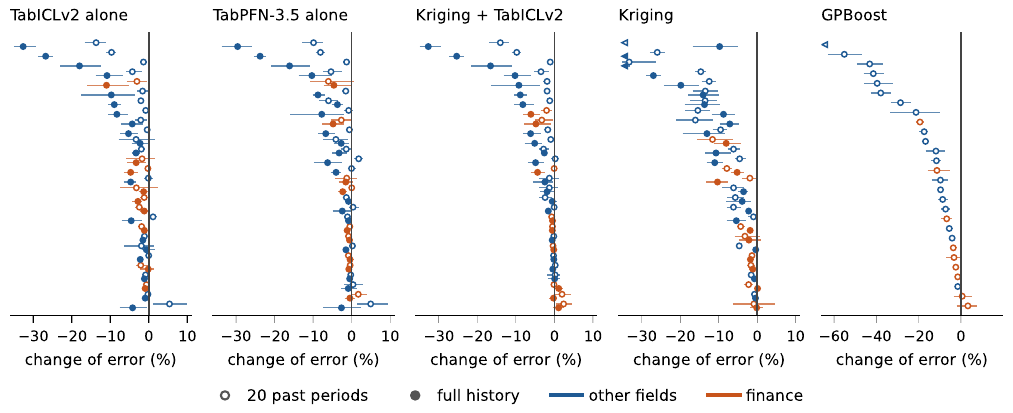}
\caption{Panel-level changes in squared error with 95\% intervals, ordered separately for each rival. Each row within a plot pairs the two histories where available. Triangles indicate estimates outside the frame. GPBoost uses a wider scale. The second plot uses TabPFN-3.5 inside replay boosting and the others use TabICLv2.}\label{fig:all}
\end{figure*}
\begin{table}[t]
\caption{TabICLv2 ablations. Change in error (\%) for the full model relative to omitting each component or fixing the coefficients, with 95\% intervals. The last row adds borrowing to the filter alone.}\label{tab:parts}
\centering\footnotesize\setlength{\tabcolsep}{2.4pt}
\input{tab/main_ablation}
\end{table}

\paragraph{What does replay add to the same model?}
We hold the foundation prediction fixed in each pair. With TabICLv2, replay boosting reduces pooled error by $4.4\%$ and has lower point estimates on 27 of 28 panels after averaging log ratios across both windows. With TabPFN-3.5, the reduction is $3.6\%$ and 26 panels favor replay. The median reductions are $2.5\%$ and $1.7\%$, respectively. With full histories the mean gains reach $6.7\%$ and $5.6\%$. At that length replay wins 25 panels against TabICLv2 and 23 against TabPFN-3.5, with no losses in either comparison (\cref{fig:all}).

\paragraph{How much comes from calibration?}
The standalone models do not recalibrate on completed test periods. We therefore give each one a coefficient learned on exactly those periods using Step 6. Relative to these calibrated predictors, replay boosting reduces error by $3.9\%$ $[1.3,8.6]$ with TabICLv2 and $3.3\%$ $[1.0,7.4]$ with TabPFN-3.5. We also let a mixture of kriging and the corresponding foundation model learn its coefficients in the same way. Replay boosting improves on these mixtures by $3.8\%$ and $3.4\%$. The choice of the correction entering the mixture matters even when both sides can learn from the same completed periods.

\paragraph{Learning from early outcomes.}
With TabICLv2, replay boosting reduces pooled error by $10.8\%$ relative to LightGBM plus kriging and by $10.9\%$ relative to trees using masked features. With 20 periods the reduction against GPBoost \citep{gpboost} is $25.5\%$. Median reductions are $6.4\%$, $5.0\%$ and $10.5\%$. Study A also compares the four-step method with full-history GPBoost across 18 panels. Replay lowers error by $17.3\%$ with 17 wins and one tie (\cref{tab:complementary}).

\paragraph{A neural process trained on the target panel.}
The advantage over the neural process is $18.3\%$ across both windows. Most of it comes from short histories, where replay wins 24 panels and loses none. With full histories the average advantage narrows to $4.6\%$ and the median to $0.8\%$. The neural process becomes competitive when several hundred periods are available (\cref{fig:tnp}). The comparison by history length is descriptive. \Cref{app:main} reports sensitivity to a numerical failure on the electricity-price panel.

\paragraph{When does each component help?}
\Cref{tab:parts} shows a division of labor. At 20 periods, adding TabICLv2 to the calibrated replay predictor lowers error by $4.8\%$. With full histories the corresponding estimate is $0.4\%$. The gain from the replay trees and the borrowed correction grows with history, from $0.5\%$ to $1.5\%$ relative to a calibrated combination of the filter and TabICLv2. Learning the coefficients also helps in both settings, reducing error by $1.0\%$ and $1.4\%$ relative to fixed coefficients.

Borrowing a correction from other fields improves the filter alone by $1.5\%$ at 20 periods and $0.8\%$ at full history. Once the target trees and the foundation model are included, the estimated incremental effect of borrowing is close to zero. This makes the source library optional for applications with sufficient target data.

\paragraph{Finance.}
On nine financial panels the reductions are $3.7\%$ against kriging, $2.4\%$ against TabICLv2 and $1.5\%$ against TabPFN-3.5. The static forecast performs better on opening gaps. For earnings, early reports provide useful information about firms yet to report.

In a separate earnings application, we forecast 104,056 US reports across 35 quarters using a single filter and target replays (\cref{tab:season}). Explained variance rises from $27.1\%$ for the static predictor to $31.3\%$ with kriging and $33.0\%$ with replay. Replay has lower squared error than both alternatives in every quarter.

%% file: tab/main_results.tex
\begin{tabular}{@{}lrcrcrcrc@{}}
\toprule
& \multicolumn{6}{c}{All 28 panels} & \multicolumn{2}{c}{9 finance panels}\\
\cmidrule(lr){2-7}\cmidrule(l){8-9}
& \multicolumn{2}{c}{20 past periods} & \multicolumn{2}{c}{full history} & \multicolumn{2}{c}{both} & \multicolumn{2}{c}{both}\\
& \% & w/t/l & \% & w/t/l & \% & w/t/l & \% & w/t/l\\
\midrule
\multicolumn{9}{@{}l}{\emph{Replay boosting with TabICLv2 vs.}}\\
TabICLv2 alone & $-2.0$ {\scriptsize[-4.2, -0.5]} & 15/11/2 & $-6.7$ {\scriptsize[-13.3, -2.8]} & 25/3/0 & $-4.4$ {\scriptsize[-8.8, -2.0]} & 40/14/2 & $-2.4$ {\scriptsize[-3.8, -1.5]} & 12/6/0\\
Kriging + TabICLv2 & $-1.7$ {\scriptsize[-4.2, -0.4]} & 14/12/2 & $-5.8$ {\scriptsize[-12.7, -1.9]} & 22/5/1 & $-3.8$ {\scriptsize[-8.5, -1.2]} & 36/17/3 & $-1.0$ {\scriptsize[-2.3, +0.2]} & 8/8/2\\
Kriging & $-11.5$ {\scriptsize[-23.0, -5.1]} & 25/3/0 & $-10.1$ {\scriptsize[-19.1, -4.3]} & 24/4/0 & $-10.8$ {\scriptsize[-19.7, -4.9]} & 49/7/0 & $-3.7$ {\scriptsize[-5.8, -1.9]} & 13/5/0\\
Masked features & $-14.2$ {\scriptsize[-25.8, -6.2]} & 23/5/0 & $-7.5$ {\scriptsize[-16.9, -1.8]} & 18/10/0 & $-10.9$ {\scriptsize[-19.7, -4.4]} & 41/15/0 & $-1.0$ {\scriptsize[-2.1, +0.1]} & 8/10/0\\
GPBoost & $-25.5$ {\scriptsize[-52.3, -9.0]} & 26/2/0 & -- & -- & -- & -- & -- & --\\
Neural process & $-29.9$ {\scriptsize[-49.9, -13.7]} & 24/4/0 & $-4.6$ {\scriptsize[-10.7, -0.5]} & 14/8/6 & $-18.3$ {\scriptsize[-32.1, -7.8]} & 38/12/6 & $-2.5$ {\scriptsize[-3.8, -1.3]} & 8/7/3\\
Static LightGBM$^{\circ}$ & $-33.8$ {\scriptsize[-52.6, -17.5]} & 23/4/1 & $-25.4$ {\scriptsize[-44.0, -11.0]} & 22/5/1 & $-29.7$ {\scriptsize[-47.9, -14.7]} & 45/9/2 & $-12.4$ {\scriptsize[-29.3, -1.2]} & 11/6/1\\
\midrule
\multicolumn{9}{@{}l}{\emph{Replay boosting with TabPFN-3.5 vs.}}\\
TabPFN-3.5 alone & $-1.6$ {\scriptsize[-3.4, -0.2]} & 12/13/3 & $-5.6$ {\scriptsize[-11.8, -2.1]} & 23/5/0 & $-3.6$ {\scriptsize[-7.6, -1.4]} & 35/18/3 & $-1.5$ {\scriptsize[-2.8, -0.5]} & 9/8/1\\
Kriging + TabPFN-3.5 & $-1.4$ {\scriptsize[-3.3, -0.3]} & 10/16/2 & $-5.3$ {\scriptsize[-11.6, -1.8]} & 20/8/0 & $-3.4$ {\scriptsize[-7.5, -1.1]} & 30/24/2 & $-1.2$ {\scriptsize[-3.0, +0.2]} & 6/11/1\\
\bottomrule
\end{tabular}

%% file: tab/main_ablation.tex
\begin{tabular}{@{}lrr@{}}
\toprule
 & 20 periods & full history\\
\midrule
Foundation model (Step 5) & $-4.8$ {\scriptsize[-12.9, -1.4]} & $-0.4$ {\scriptsize[-1.7, +0.4]}\\
Target trees and borrowed rule & $-0.5$ {\scriptsize[-1.4, +0.1]} & $-1.5$ {\scriptsize[-2.8, -0.5]}\\
\quad borrowed rule only (Step 3) & $0.0$ {\scriptsize[-0.3, +0.2]} & $0.0$ {\scriptsize[-0.3, +0.2]}\\
Calibration (Step 6) & $-1.0$ {\scriptsize[-3.0, -0.1]} & $-1.4$ {\scriptsize[-3.4, -0.2]}\\
\midrule
Borrowing at the start & $-1.5$ {\scriptsize[-2.7, -0.7]} & $-0.8$ {\scriptsize[-1.3, -0.4]}\\
\bottomrule
\end{tabular}

%% file: sec_related.tex
\section{Related Work}\label{sec:related}
\paragraph{Trees and dependence.}
GPBoost alternates tree updates and covariance estimation \citep{gpboost}. Related approaches model heterogeneous variance components \citep{gbmixed}, combine distributional boosting and domain kernels \citep{kdboost}, or study spatial panels \citep{spatialboost}. Other trees account for dependence in splitting and estimation \citep{rfgls,retco}. Spatial forests use distances to stations or neighboring observations and distances \citep{hengl2018,rfsi}. Our masked-feature baseline uses a related approach. Replay boosting trains trees on errors remaining after conditioning on partial reports.

\paragraph{Learning to condition.}
Learned posterior corrections \citep{gpcorr}, neural Vecchia approximations \citep{neuralvecchia}, learned Kalman gains \citep{kalmannet} and corrections to ensemble covariances \citep{enscov} all use data to refine a model-based update. Neural Vecchia processes also transfer across realizations of the same process. Step 3 tests transfer with the entire target field excluded. Work on learned kernels and Gaussian process priors \citep{dkt,pacoh,hyperbo} shares information across tasks through a prior. Here the transferred predictor targets errors of the conditioned filter.

\paragraph{Context-based regression.}
Transformer neural processes learn predictions conditional on a context set \citep{tnp,feng2022}. NPBoost jointly fits boosted fixed effects and neural process random effects \citep{npboost}. TabPFN and TabICL use synthetic pretraining \citep{tabpfn,tabpfn25,tabpfn3,tabiclv2}. Kriging features can improve TabPFN in soil mapping \citep{kpr}. We study such features separately from the main comparison, which combines predictions outside the foundation model.

\paragraph{Information in units of observations.}
Cluster sampling accounts for dependence within groups \citep{kish}. Prior information can be expressed as an effective sample size \citep{morita}, and prompt value has been measured in labeled examples \citep{lescao}. Our calculation equates excess risks in units of independent periods.

%% file: sec_lim.tex
\section{Scope of the Results}\label{sec:lim}
The risk calculation assumes independent periods and a common Gram matrix. The experiments assess nonlinear updates on historical panels, with varying coverage and the reporting conventions in \cref{app:set}.

%% file: sec_concl.tex
\section{Conclusion}
A good starting rule can substitute for many periods of training data. Replay boosting uses this principle to correct a covariance filter and to calibrate its blend with a foundation model. The paired comparisons show how the two complement each other. Pretraining helps most with little history. Longer histories let replay extract more value from the same early reports.

%% file: declarations.tex
\section*{Impact Statement}
Partial reports can give planners earlier estimates of demand, congestion or hospital admissions. Where delays differ systematically, evaluating errors by group and reporting time can reveal bias against late reporters. The financial applications assess forecast accuracy only.

\section*{AI Disclosure Statement}
The authors identified the problem, proposed the idea, designed the algorithm, and refined it using experimental results. Codex (OpenAI) and Claude (Anthropic) assisted with literature searches, coding, experiments, and manuscript revision. The authors verified the content, code, and results and take full responsibility for the paper.

%% file: app.tex
\input{proofs_floor}
\input{proofs_law}
\input{sec_set}
\clearpage
\section{Main Study Details}\label{app:main}
\input{tab/main_panels}

\paragraph{Evaluation cost.}
The main CPU and foundation-model runs used one desktop with an RTX 5090, ten concurrent CPU jobs and up to three concurrent GPU jobs. Together these runs took about 1 hour 50 minutes. Median times for Steps 1--4 were 74 seconds with 20 periods and 283 seconds with full history. The neural process took a further 6 hours 37 minutes for 56 panel--history fits, each an ensemble of ten networks. The timings describe the parallel evaluation, including training, and do not measure latency for a single observation.

\paragraph{Electricity prices.}
The full-history electricity-price panel required the allowed diagonal increment of $10^{-5}$ times the mean diagonal. The adaptive filter still produced non-finite values in the larger reveal regime of the 33rd selected period, affecting subsequent calibration. The paired score uses both regimes in the first 32 periods and the smaller regime in the 33rd. For the separate linear diagnostic we excluded one of 251 training periods with non-finite features. The 27-panel diagnostic gives the same median ratio and log correlation to the reported precision.

\clearpage
\begin{table}[!htbp]
\caption{Main comparisons under alternative treatments of the electricity-price panel. Entries are percentage changes with 95\% intervals over both histories except for GPBoost. A dash indicates an unaffected subset or an unavailable sensitivity calculation.}\label{tab:sens}
\centering\small\setlength{\tabcolsep}{4pt}
\input{tab/sensitivity}
\end{table}
\paragraph{Sensitivity.}
\Cref{tab:sens} sets missing filter and tree corrections to zero while retaining the foundation term, or omits the panel entirely. Both checks preserve the pooled conclusions. Without this panel the change relative to the neural process is $-16.2\%$ $[-28.1,-7.1]$ across both histories and $-4.0\%$ $[-10.2,+0.1]$ with full histories.

\begin{figure}[!htbp]
\centering
\includegraphics[width=.70\textwidth]{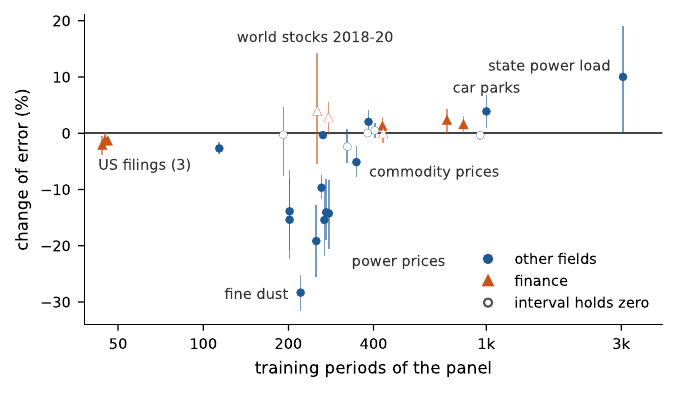}
\caption{Full-history comparison with the panel-trained neural process. Points show the percentage change in squared error for replay boosting with TabICLv2. Bars are 95\% intervals. Negative values favor replay.}\label{fig:tnp}
\end{figure}
\paragraph{History length and the neural process.}
With 20 training periods, 176 of 280 constituent networks do no better than the static forecast on their validation blocks. With full histories the count is 39. In the full-history test comparison, all 14 replay wins occur among the 18 panels with at most 350 training periods and all six neural process wins among the ten with more than 380 (\cref{fig:tnp,tab:bypanel}).

\paragraph{Role of the foundation model.}
Calibrating the filter and replay trees alone gives changes of $+2.9\%$ against TabICLv2 and $+4.8\%$ against TabPFN-3.5 with 20 periods, and $-6.3\%$ and $-4.7\%$ with full histories. The complete model benefits from both sources of information. With TabICLv2 inside replay boosting and standalone TabPFN-3.5 as the comparator, the pooled change is $-2.7\%$ $[-6.6,+0.3]$.

\clearpage
\paragraph{Exchange-level return proxy.}
We average the returns of shares still awaiting their next close at the New York close, retaining exchange--day cells with at least eight eligible shares and using the 25\% regime. In 2018--20 the 284 cells give root mean squared errors in basis points of 190 and 190 for unchanged prices, 195 and 185 for replay boosting with TabICLv2, 194 and 180 for TabICLv2, 211 and 201 for kriging, and 222 and 206 for TabPFN-3.5, for 20 periods and full history respectively. Relative to unchanged prices, the changes in squared error are $+4.9\%$ $[-21.2,+24.5]$ and $-5.9\%$ $[-31.7,+10.7]$, using 4,000 circular block resamples of length ten. This proxy omits actual fund weights, costs and execution.

\begin{table}[!htbp]
\caption{Main study by panel. Entries give percentage changes in squared error against TabICLv2 (ICL), TabPFN-3.5 (PFN), calibrated kriging with TabICLv2 (mix), kriging, masked features, the neural process (NP) and GPBoost (GPB). Replay boosting uses TabPFN-3.5 in the PFN columns and TabICLv2 elsewhere. $^*$The 95\% interval excludes zero.}\label{tab:bypanel}
\centering\scriptsize\renewcommand{\arraystretch}{1.18}\setlength{\tabcolsep}{2pt}
\input{tab/main_by_panel}
\end{table}

\clearpage
\section{Complementary Studies}\label{app:complementary}
\begin{figure}[!htbp]
\centering
\includegraphics[width=\textwidth]{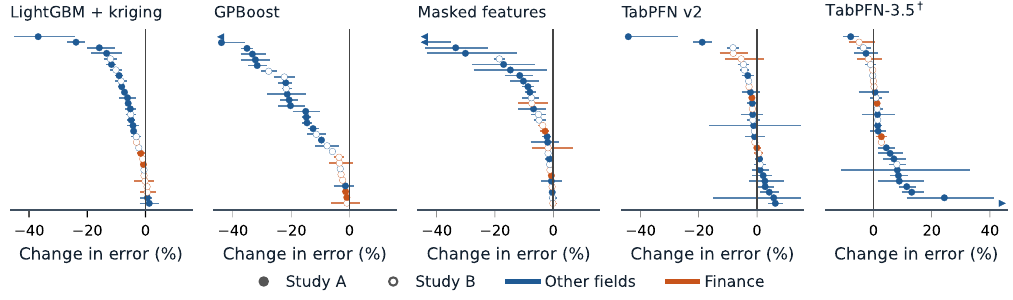}
\caption{Study A and Study B at 20 periods. Each plot orders the available panel comparisons separately. Negative values favor the study-specific method. Intervals are clipped to the frame. The last plot uses a different scale. $^\dagger$Supplementary comparison.}\label{fig:complementary}
\end{figure}

\input{tab/study_a_panels}
\input{tab/study_b_panels}
Study A evaluates Steps 1--4 on 16 panels from \emph{GiftEvalPretrain} and two US filing panels. Study B evaluates all steps with a start-augmented TabPFN v2 component on 13 panels. Both studies use the paired score of \cref{sec:exp}. \Cref{tab:complementary,fig:complementary} summarize the comparisons.

\begin{table}[!htbp]
\caption{Study-specific method relative to each comparator. Percentage changes, nominal 95\% intervals and panel wins, ties and losses. $^\dagger$Supplementary comparison. Dashes denote unavailable comparisons. GPBoost in Study B covers 12 panels at 20 periods.}\label{tab:complementary}
\centering\footnotesize\setlength{\tabcolsep}{2pt}
\input{tab/study_summary}
\end{table}

\paragraph{Study A.}
At 20 periods the comparison against TabPFN v2 gives $-3.7\%$ $[-11.8,+1.9]$, with four wins, eleven ties and three losses. It misses the criterion. Against full-history GPBoost, Steps 1--4 give $-17.3\%$ $[-26.0,-7.9]$ with 17 wins and one tie. Some full-history GPBoost fits took up to nine hours per panel. Of these three study designs, only the main one includes the panel-trained neural process.

\begin{table}[!htbp]
\caption{Study A component contrasts by training length. The five columns contain 18, 18, 17, 15 and 18 panels. Entries are changes in squared error in percent. $^*$The 95\% interval excludes zero.}\label{tab:studyAparts}
\centering\small\setlength{\tabcolsep}{5pt}
\input{tab/study_a_components}
\end{table}
\paragraph{Study A components.}
The first three rows of \cref{tab:studyAparts} compare the four-filter start with its two fixed filters, the borrowed correction plus the start with the start alone, and the addition of target replays to the borrowed correction. At 20 periods the first two changes are $-3.5\%$ $[-7.8,-0.7]$ and $-1.9\%$ $[-3.3,-0.5]$. The fourth row compares unscaled borrowing with target trees, each on top of the start. At 20 periods it gives $+0.2\%$ $[-2.6,+4.4]$ and six wins, six ties and six losses. The last row adds a separate online calibration with fixed penalty 40 and a one-period lag to Steps 1--4. Study A's primary method uses no online calibration.

\paragraph{Study B.}
GPBoost exceeded its two-hour budget for the cash panel. Across the three studies combined, 20-period comparisons cover 59 panels for kriging and masked features and 58 for GPBoost. In Study B the calibrated standalone TabPFN v2 comparison gives $-2.9\%$ $[-4.7,-1.2]$ with 9/4/0 and $-6.5\%$ $[-17.1,-1.9]$ with 8/5/0 for the short and full histories. Step 5 improves the short-window score relative to omitting it, but the full-history estimate is $+0.2\%$ with one win and five losses. At 20 periods the borrowed rule relative to the start gives $-0.6\%$ $[-2.3,+0.6]$ with 9/3/1 and misses the criterion.

\paragraph{Financial panels in Study B.}
On the six panels, changes relative to kriging are $-0.6\%$ $[-1.7,+0.3]$ with 2/4/0 and $-1.3\%$ $[-1.8,-0.8]$ with 3/3/0. Relative to TabPFN v2 they are $-3.1\%$ $[-5.6,-0.8]$ with 4/2/0 and $-2.5\%$ $[-3.9,-1.3]$ with 5/1/0. Against stock-specific regressions on two panels, the changes are $-1.0\%$ $[-4.0,+2.0]$ with 1/1/0 and $-1.4\%$ $[-2.0,-0.9]$ with 0/2/0. Neither meets both requirements. \Cref{tab:studyAshort,tab:studyAfull,tab:studyBshort,tab:studyBfull} give panel-level estimates. The exchange-level proxy in \cref{tab:funds} has its lowest error in 2007--09 under unchanged prices.

\input{tab/panel_comparisons}
\subsection{Earnings Application and Related Evidence}\label{app:rel}
Macroeconomic nowcasting uses staggered releases in factor models \citep{giannone,banbura}. Panel regressions also nowcast firm-level quantities \citep{babiipe}. Here the new observations measure the same outcome for other rows. Accounting studies document information transfer around peer announcements \citep{ramnath,thomaszhang} and relate announcement timing to the news reported \citep{chamberspenman}. Reporting order may therefore convey information about missing outcomes.

\Cref{tab:season} compares a single-filter replay model with static forecasts, timing features, a common period effect, kriging, the single filter and masked-feature trees. Forecasts use reports available earlier in the reporting sequence. This separate earnings application evaluates forecast accuracy and does not test market reactions.
\input{tab/earnings}

\section{Foundation Model Comparisons on Studies A and B}\label{app:foundation}
These supplementary analyses cover 31 panels. We first vary the competitor while holding each study's method fixed. We then compare each standalone model with replay boosting using identical foundation predictions.

\paragraph{Eight financial panels.}
The subset covers six accounting panels (two in Study A and four in Study B) and both world stock panels in Study B. Pooled error falls for all four models, by $1.3$--$2.7\%$ at 20 periods and $0.8$--$2.0\%$ with full histories (\cref{tab:financepaired}). \Cref{tab:matched} reports the same comparisons across all 31 panels.

\begin{table}[!htbp]
\caption{Replay boosting versus the same foundation model alone on eight financial panels. Changes in normalized squared error, 95\% intervals from resampling panels, and panel wins, ties and losses (w/t/l).}\label{tab:financepaired}
\centering\small\setlength{\tabcolsep}{7pt}
\input{tab/financial_panels}
\end{table}

\paragraph{Holding the study-specific method fixed.}
TabPFN-3, TabPFN-3.5 and TabICLv2 use two ensemble members, the static prediction, a context indicator, revealed residuals and up to 3,000 sampled historical rows. TabPFN v2 uses up to 700 historical rows, so comparisons also reflect context size. At 20 periods, Study A's four-step method has $8.2\%$ $[2.1,19.3]$ higher error than TabPFN-3.5 and $5.6\%$ $[0.2,12.1]$ higher error than TabICLv2 (\cref{tab:comparator,tab:comparatordetail}). In Study B the change relative to TabPFN-3.5 is $+0.2\%$ $[-1.3,+3.1]$.

\paragraph{Matching the model.}
Using each standalone prediction directly in Step 5 lowers pooled error after calibration for all four models at both lengths (\cref{tab:matched,tab:matcheddetail}). With coefficients fixed at the prior, the 20-period change against TabPFN-3.5 is $-0.5\%$ $[-2.2,+1.7]$. Feeding the filter output to the foundation model gives 20-period changes of $-1.2\%$ $[-2.7,+0.1]$ against standalone TabPFN-3.5 and $-1.3\%$ $[-3.7,+0.9]$ against standalone TabICLv2. The main study uses no such input.

\clearpage
\begin{table}[p]
\caption{Relative squared error (\%), 95\% intervals and panel wins, ties and losses. The first two blocks compare the study method or its ablation with each model. The last two compare each model with the stated baseline. Dashes mark unavailable results.}\label{tab:comparator}
\centering\footnotesize\setlength{\tabcolsep}{2pt}
\input{tab/foundation_models}
\end{table}

\begin{table}[p]
\caption{Matched foundation models across all 31 complementary panels. Percentage changes in squared error with 95\% intervals and panel wins, ties and losses. The first four blocks vary the comparator. The last fixes the coefficients of replay boosting.}\label{tab:matched}
\centering\small\setlength{\tabcolsep}{5pt}
\input{tab/matched_models}
\end{table}
\begin{table}[p]
\caption{Replay boosting with each foundation model relative to that model alone. The first three columns within each history are TabPFN v2, TabPFN-3 and TabPFN-3.5. Entries are percentage changes. $^*$The 95\% interval excludes zero.}\label{tab:matcheddetail}
\centering\normalsize\renewcommand{\arraystretch}{1.18}\setlength{\tabcolsep}{6pt}
\input{tab/matched_by_panel}
\end{table}
\begin{table}[p]
\caption{Study-specific method relative to each standalone model, in percent. Study A above the dividing line uses Steps 1--4. Study B below uses all six steps with start-augmented TabPFN v2. $^*$The 95\% interval excludes zero.}\label{tab:comparatordetail}
\centering\normalsize\renewcommand{\arraystretch}{1.18}\setlength{\tabcolsep}{6pt}
\input{tab/models_by_panel}
\end{table}

\input{component_comparisons}

%% file: proofs_floor.tex
\section{Proofs}\label{app:proofs}
\subsection{Value of Early Observations}
\begin{proof}[Proof of \cref{thm:floor}]
Condition throughout on $\mathcal F_{t-}$. For any static forecast $d_i$ the conditional risk is
$(f^*(x_i)-d_i)^2+k(x_i,x_i)+\sigma^2$. Under the additional assumptions we can also condition on $A$ without changing the innovation law. The joint covariance of $y_i$ and $y_A$ has diagonal blocks $k(x_i,x_i)+\sigma^2$ and $K_{AA}+\sigma^2 I$ and off-diagonal block $k_{Ai}^{\top}$. Gaussian conditioning gives the stated Schur complement. Each further observation subtracts its squared conditional covariance with the target divided by its conditional variance. For a common shock, $\mathbf 1$ is an eigenvector of $K_{AA}+\sigma^2 I$ with eigenvalue $|A|\tau^2+\sigma^2$. Subtracting $|A|\tau^4/(|A|\tau^2+\sigma^2)$ from $\tau^2$ yields the formula. The result for an empty set follows directly.
\end{proof}

%% file: proofs_law.tex
\subsection{Risk and Effective History}
\begin{proof}[Proof of \cref{thm:law}]
Write $z_s=H^{-1}\Phi_s^\top\epsilon_s/N$. The normal equations give
\[
 \hat\theta_\lambda-\theta
 =\frac{\sum_{s=1}^n z_s+\lambda(c-\theta)}{n+\lambda}.
\]
The $z_s$ are independent and centered, with
$\E\|z_s\|_H^2=\operatorname{tr}(H^{-1}\E[\Phi_s^\top\Omega_s\Phi_s]/N^2)=\kappa$.
Thus the cross terms vanish and the risk is $(n\kappa+\lambda^2\Delta^2)/(n+\lambda)^2$. Its derivative is $2n(\lambda\Delta^2-\kappa)/(n+\lambda)^3$. This gives \eqref{eq:law} and the limiting choices when a term vanishes. Least squares has risk $\kappa/n$, which is below $\Delta^2$ exactly when $n>\kappa/\Delta^2$ for $\Delta>0$.
\end{proof}

\begin{proof}[Proof of \cref{thm:lower}]
Condition on the designs. Since $\Omega_s\Phi_s=(aN+\sigma^2)\Phi_s$, the column space of $\Phi_s$ and its orthogonal complement are invariant under the covariance. This is also the classical condition for least squares to be best linear unbiased \citep{zyskind}. Here the two projections have zero cross-covariance and are jointly Gaussian, hence independent. The orthogonal residual has a parameter-free law. The sufficient within-period coefficient is
\[
 \tilde\theta_s=(\Phi_s^\top\Phi_s)^{-1}\Phi_s^\top e_s
 \sim \mathcal N\bigl(\theta,(a+\sigma^2/N)H^{-1}\bigr).
\]
Its distribution is independent of the design. Since the designs carry no information about $\theta$, the sample mean is sufficient in the full experiment too. Direct substitution gives $\kappa=q(a+\sigma^2/N)$. After subtracting $c$ and multiplying by $H^{1/2}$ we have a Gaussian observation with mean $\mu=H^{1/2}(\theta-c)$ in a Euclidean ball of radius $R$ and covariance $\varepsilon^2 I$, $\varepsilon^2=\kappa/(qn)$. Loss is squared Euclidean distance.

Averaging the conjugates of a linear estimator over all signed coordinate permutations cannot increase its worst risk, by convexity of squared loss and invariance of the experiment and ball. Sign changes remove all off-diagonal entries and any intercept, and permutations equalize the diagonal. The optimal linear minimax risk is therefore
\[
 \min_b \{(1-b)^2 R^2+b^2q\varepsilon^2\}
 =\frac{R^2q\varepsilon^2}{R^2+q\varepsilon^2}
 =\frac{\kappa}{n+\kappa/R^2}.
\]
This gives the upper bound. The ball is compact, convex and orthosymmetric, and its coordinatewise squares form a convex simplex. The linear minimax risk is at most $1.25$ times the unrestricted risk for this class \citep[Lemma 6 and Theorem 7]{donoho}. Taking the reciprocal gives the lower bound.
\end{proof}

\begin{proof}[Proof of \cref{thm:borrow}]
Independence and centering give
$D=\E\|\bar c-\theta\|_H^2=\tau^2+(\tau^2+v)/K$.
For deterministic $c$ the corresponding distance is $\tau^2+\|m-c\|_H^2$. Comparing these gives the criterion. Conditional on the start and target we may apply \cref{thm:law}. Averaging with a common penalty gives $(\lambda^2D+n\kappa)/(n+\lambda)^2$, minimized at $\kappa/D$ for $D>0$. For $D=0$ the start is exact almost surely.
\end{proof}

\subsection{Adaptation to Active Directions}
\begin{proof}[Proof of \cref{thm:adapt}]
Let $z=\xi+e$ be the measured coefficients. For a fixed matrix $B$, $\E\|Bz-\xi\|^2=\bar\lambda\|B-I\|_F^2+a\|B\|_F^2$. Its minimizer is $\bar\lambda I/(\bar\lambda+a)$. Given the active set, posterior means are zero on inactive coordinates and $\Lambda z_k/(\Lambda+a)$ on the active ones. Summing the corresponding variances and averaging the number of active coordinates gives the second risk. Division gives $(\bar\lambda+a)/(\Lambda+a)$, approaching one as $a\to\infty$ and $s/K$ as $a\downarrow0$.

Conditional on $\xi$, soft thresholding each $z_k$ at $\sqrt{2a\log K}$ has risk at most
$(2\log K+1)(a+\sum_k\min(\xi_k^2,a))$ by \citet[Theorem 1, Eq.~(13)]{dj94} after rescaling. For an active coordinate, $\E\min(\xi_k^2,a)\le\min(\Lambda,a)\le 2\Lambda a/(\Lambda+a)$. Averaging over the indicators gives the bound.
\end{proof}

\section{What the Linear Diagnostic Measures}\label{app:diagnostic}
Each replay provides normalized residuals $r$ and eleven features $z$. They are the starting prediction, its four constituent filters, a clipped prediction, a series-based prediction, a shrunk mean and the median of revealed residuals, a scale-adjusted shrunk mean, and the start times $(\log |A|-4)$. The two means use the factor $|A|/(|A|+2)$. The start is the average of four other features, making the design rank deficient in exact arithmetic. We retain training periods with at least one fifth of the median replay row count. For $T$ retained periods write $\langle\cdot\rangle_j$ for the row average in period $j$, and set
\[
 v=T^{-1}\sum_j\langle r^2\rangle_j,\quad
 H_j=\langle zz^\top\rangle_j/v,\quad g_j=\langle zr\rangle_j/v,\quad
 H=T^{-1}\sum_j H_j,\quad \hat\theta=H^+ T^{-1}\sum_j g_j .
\]
The pseudoinverse uses a relative cutoff of $10^{-6}$. The implementation uses the nominal column count in the variance denominator even if the effective rank is smaller. With $q=11$, set
\[
 u_j=g_j-H_j\hat\theta,\quad
 \hat\kappa=\frac{\sum_j u_j^\top H^+ u_j}{\max(T-q,1)},\qquad
 \lambda=\frac{\hat\kappa}{\max(\|\hat\theta-c\|_H^2,10^{-9})}.
\]
The filter start selects the first column. The cross-field start solves the pooled moment equations from available source panels outside the target field in the 30-panel library, with ridge $10^{-3}\operatorname{tr}(A)/q$ for summed normalized Gram matrix $A$. We include $c=0$ as a reference. For $m\in\{8,16,32,64,128,256\}$ with $m\le0.6T$, draw 60 uniform subsets $S$ of $m$ periods without replacement. Solve for the increment from $c$ using
\[
 \Big(\sum_{j\in S}H_j+\lambda H\Big)(\hat\theta_{S,\lambda}-c)
 =\sum_{j\in S}(g_j-H_jc)
\]
by least squares with relative cutoff $10^{-9}$. Compare the mean squared $H$-distance to $\hat\theta$ with $\hat\kappa/(m+\lambda)$.

\paragraph{Finite-population effect.}
The reference uses the sampled rows. To quantify this effect, assume $H_j=H$ and work on the range of $H$, retaining all positive eigenvalues. Here $\|\cdot\|_H$ is a seminorm on the full coefficient space. Each $g_j$ belongs to the range of $H$, so $\sum_j u_j=0$. The inclusion probabilities of one and two distinct periods are $m/T$ and $m(m-1)/(T(T-1))$. Expanding the squared norm of the score sum gives
\[
 \E_S\|\hat\theta_{S,\lambda}-\hat\theta\|_H^2
 =\frac{\lambda^2\|c-\hat\theta\|_H^2+m(1-m/T)\kappa_F}{(m+\lambda)^2},
 \qquad \kappa_F=\frac{\sum_j u_j^\top H^+u_j}{T-1}.
\]
The identity assumes exact solves on this subspace. The finite-population factor and the different variance denominator distinguish this target from \eqref{eq:law}. The estimates also share a reference across subset sizes. With the filter and cross-field starts, the 442 comparisons in \cref{fig:law} have median ratio $0.939$ and log correlation $0.952$. Across the 46 panels, median estimated values in periods are $29.9$ for the filter, $41.7$ for the cross-field start and $1.7$ for zero. The cross-field estimate exceeds the filter estimate in 38 panels. These are descriptive estimates for the linear diagnostic.

%% file: sec_set.tex
\section{Implementation and Evaluation}\label{app:set}
\subsection{Construction and Timing}
A row is one series in a period. \Cref{tab:mainpanels,tab:studyA,tab:studyB} list the retained panels before the evaluation cap. Training precedes testing with intervening periods excluded. We use either the last 20 training periods or all training periods to fit the static forecast, residual scales, covariance filters, replay trees and panel-specific rivals. Both windows share series selection, feature construction and target transformations. Lagged values can predate the fitting window. During testing they can include earlier test dates. A short fitting window therefore does not simulate a panel observed for only 20 periods.

\paragraph{Regular panels.}
For a regular series we use the level, the log for selected positive series, or $\log(1+\max(x,0))$ for selected nonnegative quantities. We subtract the mean of the preceding four observations of the same seasonal phase, divide by the series standard deviation of these differences on an initial prefix and clip to $[-5,5]$. The prefix is set using roughly 60\% of cumulative nonmissing observations. Inputs include lags, rolling means and dispersions, panel summaries and calendar variables. Daily series use weekday as a seasonal phase. Large panels can be thinned by sampling entire periods. Retained periods need not be consecutive calendar dates.

We construct partial-report tasks from source series in \emph{GiftEvalPretrain}, a collection associated with GIFT-Eval \citep{gifteval}. Our evaluation protocol differs from the benchmark's. Other sources include USGS streamflow, NOAA wind, the World Mortality Dataset, CDC FluSight, OpenSky, US Department of Transportation delays, Chicago bike share, PUDL electricity demand, GEANT traffic, AGMARKNET, IMF commodity prices and Rossmann sales. The Zenodo record numbers for flow, groundwater, particulate matter, global departures, electricity demand, day-ahead prices, Norwegian meters, GEANT and mobile cells are 18686475, 15584814, 10433250, 3928564, 5348396, 3562896, 8423312, 22721975 and 17815388, respectively.

\paragraph{Company filings.}
Revenue, gross profit, interest expense, selling, general and administrative expense, and income tax use changes from the same quarter a year earlier. Assets, cash, inventories and receivables use quarterly log differences. We divide by the firm's historical standard deviation of changes, clip to $[-20,20]$ and apply the inverse hyperbolic sine. Predictors include lags, size, industry and historical accounting information. We use SEC XBRL data and the earliest net-income filing date as a proxy for availability of other line items. This approximates the release order without reconstructing each filing vintage. Random offsets break same-day ties.

\paragraph{Market panels.}
The range and volume panels draw on up to 17 exchanges. For panels with market timestamps we order observations by nominal market times, breaking ties with random offsets. The international return panels have 320 shares per day. At a 25\% reveal, 40 European and 40 US outcomes are available and 240 Asian and Australian outcomes remain hidden. At 5\% only 16 rows are revealed. The two regimes thus represent different information sets. Series selection depends in part on full-sample coverage and current listings. We evaluate rows with observed targets and require positive daily volume for opening moves. This sampling can introduce survivorship and availability bias. We use revised values where historical vintages are unavailable.

\subsection{Fitting the Components}
\paragraph{Static model and scales.}
LightGBM uses learning rate $0.05$, 15 or 63 leaves, alternative minimum leaf sizes, and either randomized thresholds or feature and row subsampling. Validation on five time blocks selects the configuration separately for each panel and window. The row scale combines predictions of squared out-of-fold residuals with a regularized series estimate and a positive floor. We scale replay responses by the standard deviation of the training residuals and express predictions in compatible units.

\paragraph{Covariance estimation.}
We clip standardized inputs at $\pm4$ and use widths $0.35$, $0.7$ and $1.4$ in \eqref{eq:cov}. For each series pair, divide the sum of residual products over shared periods by the count plus a shrinkage constant selected by likelihood from $\{10,40,160\}$, and project the matrix onto the positive semidefinite cone. The fixed filters use up to 60 periods and the expanded filters up to 40, with up to 150 rows each. We use 60 multiplicative updates to fit the historical expanded weights. For adaptation we floor each non-noise reference weight at $10^{-6}$ times the historical noise variance. With $\alpha=K_\lambda^{-1}r_A$, a step for \eqref{eq:adapt} is
\[
 \lambda_k\leftarrow\lambda_k
 \sqrt{\frac{\lambda_k\alpha^\top K_k\alpha+\nu_k\lambda_k^0/\lambda_k}
 {\lambda_k\operatorname{tr}(K_\lambda^{-1}K_k)+\nu_k}} .
\]
At a positive fixed point the derivative of \eqref{eq:adapt} vanishes. The implementation guards against negative quadratic forms and traces due to rounding. Each dense solve involves at most 300 revealed rows.

\paragraph{Source library.}
Study A draws on 30 source panels in eight fields. The main study and Study B use 48 in nine fields, including the 18 Study A panels. We exclude the target field before fitting and validation. Source lengths are 10, 20, 40, 80 and up to 320 periods where available. We sample up to 3,000 rows per source and length. Weights in \eqref{eq:borrow} include a common multiplier of $5\times3{,}000$ in the implementation, setting their scale relative to regularization. Trees have 15 leaves, learning rate $0.04$, at least 1,000 rows per leaf, a feature fraction of $0.3$ per node and $\ell_2$ penalty 20.

\paragraph{Target replays and transfer weight.}
Set $R=\min(2400,\max(800,4T))$. Repeat a random permutation of periods to length $R$ if $R\ge T$. Otherwise sample $R$ distinct periods. Per mask sample up to $\max(10,\lfloor M/R\rfloor)$ hidden rows, with $M=40{,}000$ for a short window and $100{,}000$ for the full window. For each represented period $j$ compute row averages $a_j=\langle b_i^2\rangle_j$ and $d_j=\langle b_i(r_i-m_{0i})\rangle_j$. With bars denoting means over $J$ represented periods, use
\[
 g_b=\frac{\sum_jd_j}{\max(\sum_ja_j,10^{-12})},\quad
 k_b=\frac{\sum_j(d_j-g_ba_j)^2}{0.15J\max(\bar a^2,10^{-12})},\qquad
 \gamma=\max\left(0,\frac{Jg_b+k_b}{J+k_b}\right).
\]
Target trees have 15 leaves, learning rate $0.05$ and early stopping on five blocks of periods.

\paragraph{Foundation models.}
The main study uses two ensemble members without task-specific fine-tuning, with TabICLv2 (package 2.2.1, regression weights dated 12 February 2026) or TabPFN-3.5 (package 10.5.0, weights dated 9 September 2026). The TabPFN-3.5 weights and row-level predictions stayed on the local machine for noncommercial research. We report aggregate scores only. In Study B, TabPFN v2 \citep{tabpfn} has up to 700 historical rows. The Study B component in Step 5 also receives a filter prediction for each row, using deletion estimates for revealed rows and replay estimates for historical rows. Standalone comparators with this feature are marked \emph{+ start}.

\paragraph{Calibration.}
Let $H_j,s_j$ be the Step 6 moments and $H,s$ their averages over the $n$ available periods. A period becomes eligible at the next evaluated period, or after a two-period lag for filings. We use only evaluated periods. For $n\ge1$ set $g_\beta=[(n+15)H+10^{-9}I]^{-1}ns$ and $u_j=s_j-H_jg_\beta$. With $q$ components and $n>1$ set
\[
 L=\frac{1}{0.1q(n-1)}\sum_{j=1}^n\sum_{k=1}^q
 \frac{u_{jk}^2}{\max(H_{kk},10^{-12})^2},\qquad
 \lambda=\exp\left(\frac{5\log 15+(n-1)\log\max(L,10^{-3})}{n+4}\right).
\]
For $n=1$ take $\lambda=15$. This diagonal approximation measures variability in coefficient units. It differs from the trace in \eqref{eq:kappa}. A calibrated standalone predictor uses one component with prior coefficient one. The kriging mixture uses the kriging correction and the difference between the foundation and kriging corrections, with prior coefficients $(1,1/2)$.

\subsection{Comparators and Uncertainty}
\paragraph{Classical and replay baselines.}
Kriging uses a common level and three similarity kernels fitted to out-of-fold residuals. GPBoost uses the selected tree settings with a separate Gaussian process realization per period and a 30-neighbor Vecchia approximation above 150 rows. Masked-feature trees use residual summaries, neighbors and counts without covariance predictions, selecting whether to include raw inputs by validation. For the target-tree baseline without transfer in \cref{tab:complementary}, Study A uses a single fixed filter and unshrunk target trees. Study B uses the four-filter start and target trees weighted by $w_T$. The stock-specific regression uses mean European and US outcomes and sector information, with ridge shrinkage towards a pooled regression.

\paragraph{Transformer neural process.}
We use a point-prediction variant of a transformer neural process with efficient queries \citep{tnp,feng2022}. Context rows attend to one another, and queries attend to the context. The network has four layers of width 128 and four heads. It predicts the static residual under squared loss with initial output zero. Inputs include the static forecast and a series identifier masked with probability $0.1$ during training. We train on batches of 16 replays with AdamW, peak learning rate $5\times10^{-4}$, weight decay $0.01$, 300 warm-up steps and cosine decay. Validation occurs every 150 steps, with patience 20 and at most 12,000 steps. We average ten networks from five time folds and two seeds. We compare their ensemble mean with the other predictors.

\paragraph{Sampling and intervals.}
The main study and Study B use the same evaluated periods for all methods within a panel. The 300-period cap precedes selection of up to 50 evenly spaced periods. It truncates the test spans for market indices, US electricity demand and a household panel. Study A uses up to 300 periods for conventional methods and pairs foundation comparisons on at most 50 evaluated periods. In the main study, predictions from both foundation models must be available before pairwise masking.

For $m$ evaluated periods the circular block bootstrap uses 2,000 draws, block length $l=\min(10,\max(1,\lfloor m/8\rfloor))$, and $\lfloor m/l\rfloor$ blocks per draw. We keep full-sample normalizers fixed. Pooled percentile intervals use 20,000 draws of fields with replacement, followed by sampling the original number of panels with replacement in each drawn field. In finance we resample panels alone. The supplementary Study A full-history comparison with TabPFN v2 uses 500 and 3,000 draws, respectively. Resampling fixed predictions does not refit the models or simulate new calibration paths. Intervals depend on the grouping and block length.

%% file: tab/main_panels.tex
\begin{table}[!htbp]
\caption{Main study. Panel sizes before test-period subsampling and masking.}\label{tab:mainpanels}
\centering\footnotesize\setlength{\tabcolsep}{4pt}
\begin{tabular}{@{}lllrrrrr@{}}\toprule
 & & & \multicolumn{2}{c}{training} & \multicolumn{2}{c}{test} & \\
Field & Quantity & Period & periods & rows & periods & rows & inputs\\\midrule
Finance & Share price ranges, up to 17 exchanges, 2021--24 & day & 430 & 127{,}280 & 286 & 84{,}656 & 18\\
 & Shares traded in the same markets, 2010--12 & day & 433 & 96{,}992 & 287 & 64{,}288 & 18\\
 & Move from the last close to the opening price, 2013--14 & day & 277 & 66{,}480 & 183 & 43{,}920 & 18\\
 & Return of shares at the New York close, 2018--20 & day & 253 & 80{,}960 & 168 & 53{,}760 & 18\\
 & Return of indices, US funds, futures, currencies, 2010--14 & day & 727 & 73{,}124 & 484 & 48{,}336 & 16\\
 & High-low range of 204 contracts on Binance & hour & 832 & 163{,}361 & 210 & 41{,}582 & 26\\
 & US firms, change in interest expense & quarter & 44 & 63{,}534 & 11 & 9{,}360 & 22\\
 & US firms, change in SG\&A expense & quarter & 45 & 39{,}415 & 12 & 10{,}254 & 22\\
 & US firms, change in income tax & quarter & 46 & 89{,}910 & 12 & 22{,}203 & 22\\
Weather & Flow of 600 US rivers & day & 272 & 162{,}904 & 64 & 38{,}211 & 24\\
 & Groundwater depth, 600 wells in England & month & 323 & 86{,}590 & 92 & 21{,}293 & 22\\
 & Fine dust, 600 Chinese counties & week & 221 & 127{,}473 & 56 & 33{,}600 & 22\\
 & Wind speed, 600 US stations & day & 262 & 154{,}614 & 75 & 44{,}068 & 24\\
Health & Deaths in 50 countries & week & 404 & 20{,}128 & 106 & 5{,}015 & 22\\
 & Hospital admissions with influenza, US states & week & 192 & 9{,}907 & 51 & 2{,}652 & 22\\
Transport & Departures at 397 bike stations, Chicago & day & 384 & 152{,}448 & 111 & 44{,}067 & 24\\
 & Departure delay, 186 US airports & day & 202 & 35{,}449 & 46 & 7{,}844 & 24\\
 & Occupancy of 165 car parks, Moscow & hour & 1{,}002 & 165{,}047 & 238 & 39{,}139 & 26\\
 & Departures at 531 airports, 2019--20 & day & 278 & 147{,}618 & 83 & 44{,}073 & 24\\
Energy & Electricity demand of US states & hour & 3{,}046 & 155{,}346 & 758 & 38{,}658 & 26\\
 & Day-ahead price at 600 nodes, five US markets & day & 251 & 150{,}556 & 65 & 38{,}905 & 24\\
 & Electricity use of 600 Norwegian homes & hour & 265 & 159{,}000 & 73 & 43{,}800 & 26\\
Computing & Load of 565 machines, Alibaba & half hour & 202 & 113{,}475 & 56 & 31{,}288 & 26\\
 & Traffic between nodes of GEANT & hour & 381 & 163{,}681 & 108 & 45{,}784 & 26\\
 & Use of 130 mobile cells & hour & 952 & 114{,}951 & 290 & 34{,}159 & 26\\
Economy & Wholesale prices, Indian farm markets & week & 114 & 59{,}638 & 31 & 16{,}076 & 22\\
 & World commodity prices, IMF & month & 348 & 17{,}400 & 89 & 4{,}450 & 22\\
Sales & Sales of 600 German drug stores & day & 268 & 143{,}328 & 83 & 45{,}673 & 24\\
\bottomrule
\end{tabular}\end{table}

%% file: tab/sensitivity.tex
\begin{tabular}{@{}lrrr@{}}
\toprule
Against & finite pairs & zeroed terms & panel omitted\\
\midrule
TabICLv2 alone & $-4.4$ {\scriptsize[-8.8, -2.0]} & $-4.4$ {\scriptsize[-8.8, -1.9]} & $-4.4$ {\scriptsize[-9.0, -1.9]}\\
TabPFN-3.5 (matched) & $-3.6$ {\scriptsize[-7.6, -1.4]} & -- & $-3.7$ {\scriptsize[-7.8, -1.4]}\\
kriging mixed with TabICLv2 & $-3.8$ {\scriptsize[-8.5, -1.2]} & $-3.8$ {\scriptsize[-8.5, -1.2]} & $-3.8$ {\scriptsize[-8.6, -1.1]}\\
kriging mixed with TabPFN-3.5 & $-3.4$ {\scriptsize[-7.5, -1.1]} & -- & $-3.4$ {\scriptsize[-7.6, -1.0]}\\
LightGBM + kriging & $-10.8$ {\scriptsize[-19.7, -4.9]} & $-10.7$ {\scriptsize[-19.5, -4.9]} & $-9.8$ {\scriptsize[-17.5, -4.6]}\\
masked features & $-10.9$ {\scriptsize[-19.7, -4.4]} & $-10.9$ {\scriptsize[-19.7, -4.4]} & $-10.5$ {\scriptsize[-19.4, -4.1]}\\
GPBoost, 20 periods & $-25.5$ {\scriptsize[-52.3, -9.0]} & -- & $-24.1$ {\scriptsize[-51.4, -8.5]}\\
neural process & $-18.3$ {\scriptsize[-32.1, -7.8]} & $-18.3$ {\scriptsize[-32.2, -7.8]} & $-16.2$ {\scriptsize[-28.1, -7.1]}\\
Finance, LightGBM + kriging & $-3.7$ {\scriptsize[-5.8, -1.9]} & -- & --\\
Finance, TabICLv2 alone & $-2.4$ {\scriptsize[-3.8, -1.5]} & -- & --\\
Finance, TabPFN-3.5 (matched) & $-1.5$ {\scriptsize[-2.8, -0.5]} & -- & --\\
\bottomrule
\end{tabular}

%% file: tab/main_by_panel.tex
\begin{tabular}{@{}lrrrrrrrrrrrrr@{}}
\toprule
 & \multicolumn{7}{c}{20 past periods} & \multicolumn{6}{c}{full history}\\
\cmidrule(lr){2-8}\cmidrule(l){9-14}
 & ICL & PFN & mix & krig. & mask. & NP & GPB & ICL & PFN & mix & krig. & mask. & NP\\
\midrule
World stocks, daily range & $-1.2$$^*$ & $-0.5$ & $-0.1$ & $-2.2$$^*$ & $-2.0$ & $-1.3$ & $-2.4$$^*$ & $-2.8$$^*$ & $-1.2$$^*$ & $+1.1$$^*$ & $+0.1$ & $+0.7$ & $+1.3$$^*$\\
World stocks, volume & $-3.2$ & $+1.7$$^*$ & $+2.0$ & $-0.9$ & $-0.4$ & $-9.8$$^*$ & $+0.6$ & $-1.3$ & $-0.4$ & $-0.2$ & $-0.1$ & $+1.3$ & $0.0$\\
World stocks, opening move & $-1.8$ & $-1.3$ & $+2.4$$^*$ & $-11.6$$^*$ & $+2.3$ & $-4.0$ & $-11.3$$^*$ & $-3.3$$^*$ & $-1.5$ & $+1.1$ & $-8.1$$^*$ & $+1.6$ & $+2.8$\\
World stocks 2018--20 & $-2.1$$^*$ & $-6.0$ & $-3.3$$^*$ & $-3.2$ & $-1.6$ & $-9.3$ & $+3.3$ & $-0.1$ & $-4.6$$^*$ & $-4.8$$^*$ & $-2.2$ & $+2.8$ & $+3.9$\\
Indices, funds, futures & $-3.1$$^*$ & $-2.7$$^*$ & $-2.0$$^*$ & $-1.9$$^*$ & $-5.3$$^*$ & $-8.6$$^*$ & $-3.3$$^*$ & $-11.0$$^*$ & $-4.8$$^*$ & $-6.1$$^*$ & $-10.3$$^*$ & $-1.4$ & $+2.3$$^*$\\
Crypto, hourly range & $-0.2$ & $0.0$ & $-0.1$ & $-7.9$$^*$ & $-5.3$$^*$ & $-12.6$$^*$ & $-19.4$$^*$ & $-4.7$$^*$ & $-2.3$$^*$ & $-4.4$$^*$ & $-5.2$$^*$ & $-1.5$$^*$ & $+1.6$$^*$\\
Interest expense & $-0.6$ & $-0.8$$^*$ & $-0.4$ & $-4.3$$^*$ & $-2.2$$^*$ & $-3.1$$^*$ & $-6.7$$^*$ & $-1.0$$^*$ & $-0.4$ & $-0.2$ & $-1.8$$^*$ & $-1.7$$^*$ & $-2.1$$^*$\\
Overhead (SG\&A) & $-2.5$$^*$ & $-0.4$ & $-0.7$$^*$ & $-1.6$$^*$ & $-2.2$$^*$ & $-0.8$ & $-3.6$$^*$ & $-1.2$$^*$ & $-0.7$$^*$ & $-0.5$$^*$ & $-1.1$$^*$ & $-0.7$ & $-1.2$$^*$\\
Income tax & $-1.9$$^*$ & $-0.8$$^*$ & $-0.5$ & $-1.4$$^*$ & $-1.0$$^*$ & $-1.2$$^*$ & $-1.5$$^*$ & $-1.2$$^*$ & $-0.5$$^*$ & $-0.5$$^*$ & $-1.8$$^*$ & $-1.3$$^*$ & $-1.3$$^*$\\
\midrule
River flow & $-1.4$$^*$ & $-1.3$$^*$ & $-1.1$$^*$ & $-12.5$$^*$ & $-10.7$$^*$ & $-20.0$$^*$ & $-37.9$$^*$ & $-18.0$$^*$ & $-16.1$$^*$ & $-16.6$$^*$ & $-19.8$$^*$ & $-21.5$$^*$ & $-14.1$$^*$\\
Groundwater & $-0.8$ & $-0.6$ & $-1.2$$^*$ & $-13.5$$^*$ & $-15.9$$^*$ & $-26.9$$^*$ & $-28.6$$^*$ & $-8.3$$^*$ & $-6.7$$^*$ & $-8.2$$^*$ & $-14.0$$^*$ & $-12.5$$^*$ & $-2.4$\\
Fine dust & $-13.7$$^*$ & $-9.9$$^*$ & $-14.0$$^*$ & $-25.9$$^*$ & $-30.0$$^*$ & $-70.2$$^*$ & $-39.6$$^*$ & $-32.6$$^*$ & $-29.6$$^*$ & $-32.7$$^*$ & $-43.6$$^*$ & $-41.5$$^*$ & $-28.4$$^*$\\
Wind speed & $-9.7$$^*$ & $-8.1$$^*$ & $-9.8$$^*$ & $-14.6$$^*$ & $-18.3$$^*$ & $-44.4$$^*$ & $-16.7$$^*$ & $-26.8$$^*$ & $-23.8$$^*$ & $-25.4$$^*$ & $-26.9$$^*$ & $-28.3$$^*$ & $-9.7$$^*$\\
\midrule
Deaths & $-1.9$$^*$ & $-6.0$$^*$ & $-2.8$$^*$ & $-6.1$$^*$ & $-14.7$$^*$ & $-34.9$$^*$ & $-9.7$$^*$ & $-3.3$$^*$ & $-3.7$$^*$ & $-2.6$$^*$ & $-3.5$$^*$ & $-3.1$$^*$ & $+0.5$\\
Influenza & $-1.9$ & $+0.4$ & $-2.4$$^*$ & $-5.7$$^*$ & $-30.7$$^*$ & $-42.9$$^*$ & $-11.8$$^*$ & $-0.6$ & $-0.9$ & $-0.6$ & $-3.9$$^*$ & $-3.7$ & $-0.3$\\
\midrule
Bike stations & $-0.4$ & $-1.4$ & $+0.2$ & $-1.0$ & $-36.2$$^*$ & $-38.7$$^*$ & $-1.5$$^*$ & $-5.3$$^*$ & $-3.2$$^*$ & $-4.9$$^*$ & $-5.4$$^*$ & $-2.8$$^*$ & $+2.0$$^*$\\
Flight delays & $-4.3$$^*$ & $-5.4$$^*$ & $-3.5$$^*$ & $-6.1$$^*$ & $-19.8$$^*$ & $-39.3$$^*$ & $-7.2$$^*$ & $-10.9$$^*$ & $-10.3$$^*$ & $-10.2$$^*$ & $-10.7$$^*$ & $-13.2$$^*$ & $-15.4$$^*$\\
Car parks & $+1.1$$^*$ & $+1.8$$^*$ & $+0.2$ & $-15.4$$^*$ & $-6.7$$^*$ & $-32.5$$^*$ & $-41.4$$^*$ & $-4.6$$^*$ & $-6.2$$^*$ & $+0.1$ & $-8.8$$^*$ & $+1.5$ & $+3.9$$^*$\\
Flights & $-0.1$ & $0.0$ & $-0.9$$^*$ & $-13.5$$^*$ & $-20.7$$^*$ & $-38.2$$^*$ & $-21.2$$^*$ & $-4.7$$^*$ & $-4.0$$^*$ & $-5.1$$^*$ & $-13.7$$^*$ & $-8.1$$^*$ & $-14.3$$^*$\\
\midrule
State power load & $+5.4$$^*$ & $+4.9$$^*$ & $-1.3$ & $-61.3$$^*$ & $-59.3$$^*$ & $-78.7$$^*$ & $-96.0$$^*$ & $-4.2$$^*$ & $-2.6$ & $-2.5$$^*$ & $-9.8$$^*$ & $-4.5$ & $+10.0$$^*$\\
Power prices & $-2.1$$^*$ & $+0.4$ & $-1.7$$^*$ & $-33.2$$^*$ & $-22.5$$^*$ & $-78.8$$^*$ & $-55.1$$^*$ & $-4.3$$^*$ & $-2.4$$^*$ & $-6.2$$^*$ & $-37.1$$^*$ & $-18.9$$^*$ & $-19.2$$^*$\\
Households, Norway & $-1.1$$^*$ & $-1.1$$^*$ & $+0.2$$^*$ & $-1.6$$^*$ & $-0.1$ & $-2.3$$^*$ & $-4.2$$^*$ & $-1.5$$^*$ & $-0.8$$^*$ & $-0.4$$^*$ & $-0.7$$^*$ & $-0.4$$^*$ & $-0.3$$^*$\\
\midrule
Machines, Alibaba & $-1.6$$^*$ & $-0.8$ & $-1.9$$^*$ & $-9.5$$^*$ & $-10.0$$^*$ & $-33.2$$^*$ & $-17.4$$^*$ & $-9.7$$^*$ & $-7.8$$^*$ & $-9.2$$^*$ & $-13.0$$^*$ & $-13.1$$^*$ & $-13.9$$^*$\\
GEANT traffic & $-0.2$ & $-0.2$ & $-0.2$ & $-4.7$$^*$ & $-5.7$$^*$ & $-5.1$$^*$ & $-9.6$$^*$ & $-0.9$$^*$ & $-0.5$$^*$ & $-0.2$$^*$ & $-0.4$$^*$ & $-0.1$ & $0.0$\\
Mobile cells & $-0.8$$^*$ & $-1.4$$^*$ & $-0.2$ & $-0.7$$^*$ & $-1.6$$^*$ & $-6.0$$^*$ & $-11.6$$^*$ & $-1.1$$^*$ & $-0.8$$^*$ & $-0.6$$^*$ & $-0.5$ & $-0.6$$^*$ & $-0.4$\\
\midrule
Farm prices, India & $0.0$ & $+0.2$ & $-0.1$ & $-6.2$$^*$ & $-2.4$$^*$ & $-2.5$$^*$ & $-8.6$$^*$ & $-2.2$$^*$ & $-1.5$$^*$ & $-1.6$$^*$ & $-2.2$$^*$ & $-2.2$$^*$ & $-2.7$$^*$\\
Commodity prices & $-3.3$ & $-4.1$$^*$ & $-1.3$ & $-16.1$$^*$ & $-8.9$$^*$ & $-17.1$$^*$ & $-43.1$$^*$ & $-2.3$$^*$ & $-2.7$$^*$ & $-1.9$$^*$ & $-7.1$$^*$ & $-4.2$$^*$ & $-5.2$$^*$\\
\midrule
Drug stores & $-2.1$$^*$ & $-1.5$$^*$ & $-1.9$$^*$ & $-4.6$$^*$ & $-27.1$$^*$ & $-32.8$$^*$ & $-5.5$$^*$ & $-9.0$$^*$ & $-8.7$$^*$ & $-8.9$$^*$ & $-11.0$$^*$ & $-14.7$$^*$ & $-15.5$$^*$\\
\bottomrule
\end{tabular}

%% file: tab/study_a_panels.tex
\begin{table}[!htbp]
\caption{Study A. Panel sizes before test-period subsampling and masking.}\label{tab:studyA}
\centering\small
\begin{tabular}{@{}lllrrrrr@{}}\toprule
 & & & \multicolumn{2}{c}{training} & \multicolumn{2}{c}{test} & \\
Field & Source and quantity & Period & periods & rows & periods & rows & inputs\\\midrule
Traffic & PEMS03, road flow & hour & 370 & 130{,}980 & 177 & 62{,}658 & 26\\
 & PEMS04, road flow & hour & 375 & 106{,}875 & 283 & 80{,}655 & 26\\
 & PEMS08, road flow & hour & 432 & 60{,}912 & 298 & 42{,}018 & 26\\
 & LOS-LOOP, road speed & hour & 698 & 144{,}486 & 283 & 58{,}581 & 26\\
 & Hangzhou metro, passengers & hour & 259 & 20{,}720 & 85 & 6{,}800 & 26\\
Energy & Ideal, energy use of homes & hour & 2{,}052 & 163{,}816 & 297 & 36{,}526 & 26\\
 & GEFCom 2012, load by zone & hour & 7{,}828 & 156{,}560 & 300 & 6{,}000 & 26\\
Health & CDC ILINet, flu visits by region & week & 1{,}154 & 48{,}099 & 173 & 12{,}571 & 22\\
 & CDC laboratories, flu tests & week & 1{,}064 & 33{,}040 & 263 & 5{,}260 & 22\\
Computing & Azure 2017, load of machines & 30 min & 376 & 153{,}326 & 111 & 37{,}242 & 26\\
 & Borg 2011, load of tasks & 30 min & 144 & 83{,}906 & 43 & 25{,}317 & 25\\
Weather & CMIP6 climate run, temperature & day & 1{,}440 & 122{,}400 & 300 & 25{,}500 & 24\\
 & CMIP6 climate run, wind & day & 1{,}440 & 122{,}400 & 300 & 25{,}500 & 24\\
Economy & GoDaddy, small firms by county & month & 24 & 14{,}400 & 8 & 4{,}800 & 22\\
 & Tourism, visitors by region & month & 196 & 60{,}554 & 57 & 19{,}439 & 22\\
 & FRED-MD, US indicators & month & 561 & 60{,}027 & 143 & 15{,}280 & 22\\
Finance & US firms, change in revenue & quarter & 42 & 78{,}435 & 11 & 19{,}906 & 21\\
 & US firms, change in total assets & quarter & 44 & 123{,}653 & 11 & 34{,}398 & 21\\
\bottomrule
\end{tabular}\end{table}

%% file: tab/study_b_panels.tex
\begin{table}[!htbp]
\caption{Study B. Panel sizes before test-period subsampling and masking.}\label{tab:studyB}
\centering\small
\begin{tabular}{@{}lllrrrrr@{}}\toprule
 & & & \multicolumn{2}{c}{training} & \multicolumn{2}{c}{test} & \\
Field & Source and quantity & Period & periods & rows & periods & rows & inputs\\\midrule
Finance & World stocks at the New York close, 2024--26 & day & 292 & 93{,}440 & 193 & 61{,}760 & 18\\
 & World stocks at the New York close, 2007--09 & day & 259 & 82{,}880 & 172 & 55{,}040 & 18\\
 & US firms, change in gross profit & quarter & 46 & 49{,}646 & 12 & 9{,}958 & 22\\
 & US firms, change in cash & quarter & 49 & 128{,}583 & 12 & 28{,}609 & 22\\
 & US firms, change in inventory & quarter & 48 & 64{,}494 & 12 & 16{,}378 & 22\\
 & US firms, change in receivables & quarter & 47 & 73{,}674 & 12 & 18{,}378 & 22\\
Traffic & PEMS07, road flow & hour & 272 & 133{,}008 & 121 & 59{,}169 & 26\\
Energy & Load of 64 residential units & hour & 2{,}692 & 160{,}592 & 743 & 39{,}549 & 26\\
Weather & ERA5, humidity near the ground & day & 272 & 23{,}120 & 72 & 6{,}120 & 24\\
 & GHCN, minimum temperature, Europe & day & 243 & 143{,}829 & 66 & 38{,}734 & 24\\
Health & Patients by medical product & month & 56 & 33{,}600 & 16 & 9{,}600 & 22\\
 & COVID-19 cases by US county & week & 112 & 66{,}864 & 31 & 18{,}507 & 22\\
Web & Wikipedia, page views from 2020 & day & 244 & 145{,}550 & 73 & 43{,}513 & 24\\
\bottomrule
\end{tabular}\end{table}

%% file: tab/study_summary.tex
\begin{tabular}{@{}lrcrcrcrc@{}}
\toprule
& \multicolumn{4}{c}{Study A, 18 panels, Steps 1--4} & \multicolumn{4}{c}{Study B, 13 panels, all steps}\\
\cmidrule(lr){2-5}\cmidrule(l){6-9}
& \multicolumn{2}{c}{20 past periods} & \multicolumn{2}{c}{full history} & \multicolumn{2}{c}{20 past periods} & \multicolumn{2}{c}{full history}\\
Error against & \% & w/t/l & \% & w/t/l & \% & w/t/l & \% & w/t/l\\
\midrule
Static LightGBM & $-40.2$ {\scriptsize[-59.7, -17.5]} & 17/1/0 & $-27.8$ {\scriptsize[-44.1, -12.2]} & 16/2/0 & $-14.7$ {\scriptsize[-36.5, -4.9]} & 12/1/0 & $-12.6$ {\scriptsize[-31.0, -3.4]} & 9/4/0\\
LightGBM + kriging & $-9.3$ {\scriptsize[-15.5, -4.5]} & 16/2/0 & $-10.5$ {\scriptsize[-15.2, -5.7]} & 17/1/0 & $-3.6$ {\scriptsize[-8.4, -1.0]} & 9/4/0 & $-5.4$ {\scriptsize[-14.0, -1.4]} & 9/4/0\\
GPBoost, one GP per period & $-22.8$ {\scriptsize[-31.3, -12.6]} & 16/2/0 & $-17.3$ {\scriptsize[-26.0, -7.9]} & 17/1/0 & $-9.9$ {\scriptsize[-20.4, -4.0]} & 10/2/0 & -- & --\\
Masked features & $-16.9$ {\scriptsize[-29.6, -5.6]} & 15/3/0 & $-7.5$ {\scriptsize[-11.4, -3.4]} & 14/4/0 & $-4.2$ {\scriptsize[-9.4, -1.7]} & 9/4/0 & $-5.5$ {\scriptsize[-14.5, -1.2]} & 8/4/1\\
TabPFN v2 & $-3.7$ {\scriptsize[-11.8, +1.9]} & 4/11/3 & $-9.4$ {\scriptsize[-16.8, -3.0]}$^{\dagger}$ & 14/3/1 & $-3.1$ {\scriptsize[-4.8, -1.2]} & 9/4/0 & $-6.8$ {\scriptsize[-17.1, -2.2]} & 11/2/0\\
TabPFN v2 + start & -- & -- & -- & -- & $-1.6$ {\scriptsize[-2.2, -1.0]} & 11/2/0 & $-2.4$ {\scriptsize[-4.7, -1.2]} & 11/2/0\\
TabPFN-3.5$^{\dagger}$ & $+8.2$ {\scriptsize[+2.1, +19.3]} & 1/6/11 & $-2.8$ {\scriptsize[-8.4, +1.3]} & 8/7/3 & $+0.2$ {\scriptsize[-1.3, +3.1]} & 1/9/3 & $-3.2$ {\scriptsize[-9.4, -0.6]} & 7/5/1\\
TabPFN-3.5 + start$^{\dagger}$ & -- & -- & -- & -- & $+1.2$ {\scriptsize[+0.3, +3.3]} & 0/5/8 & $-0.9$ {\scriptsize[-2.3, 0.0]} & 4/8/1\\
Target trees without transfer & $-3.9$ {\scriptsize[-6.4, -1.7]} & 13/3/2 & $-1.0$ {\scriptsize[-1.5, -0.5]} & 13/5/0 & $-1.3$ {\scriptsize[-2.8, -0.4]} & 8/5/0 & $+0.2$ {\scriptsize[-0.1, +0.6]} & 1/7/5\\
Ours without Step 5 & -- & -- & -- & -- & $-0.7$ {\scriptsize[-1.5, -0.1]} & 6/6/1 & $+0.2$ {\scriptsize[0.0, +0.6]} & 1/7/5\\
\bottomrule
\end{tabular}

%% file: tab/study_a_components.tex
\begin{tabular}{@{}lrrrrr@{}}
\toprule
Past periods & 10 & 20 & 40 & 80 & all\\
\midrule
weights that adapt & $-6.3$$^*$ & $-3.5$$^*$ & $-3.0$$^*$ & $-2.0$$^*$ & $-0.6$$^*$\\
borrowed rule & $-2.0$$^*$ & $-1.9$$^*$ & $-2.1$$^*$ & $-2.0$$^*$ & $-1.8$$^*$\\
own replays on top & $-3.2$ & $-1.3$ & $-2.0$$^*$ & $-0.4$ & $-1.4$$^*$\\
borrowed vs. target trees & $+2.0$ & $+0.2$ & $+1.1$ & $0.0$ & $+1.2$$^*$\\
online coefficients ($\lambda=40$) & $-2.1$$^*$ & $-1.4$$^*$ & $-1.3$$^*$ & $-1.5$$^*$ & $-0.2$\\
\bottomrule
\end{tabular}

%% file: tab/panel_comparisons.tex
\begin{table}[!htbp]
\caption{Study A with 20 training periods. Change in relative squared error (\%). $^*$The 95\% interval excludes zero.}\label{tab:studyAshort}
\centering\small
\input{tab/study_a_short}
\end{table}
\begin{table}[!htbp]
\caption{Study A with full histories. Change in relative squared error (\%). $^*$The 95\% interval excludes zero.}\label{tab:studyAfull}
\centering\small
\input{tab/study_a_full}
\end{table}
\begin{table}[!htbp]
\caption{Study B with 20 training periods. Change in relative squared error (\%). $^*$The 95\% interval excludes zero. A dash indicates a timeout.}\label{tab:studyBshort}
\centering\small
\input{tab/study_b_short}
\end{table}
\begin{table}[!htbp]
\caption{Study B with full histories. Change in relative squared error (\%). $^*$The 95\% interval excludes zero.}\label{tab:studyBfull}
\centering\small
\input{tab/study_b_full}
\end{table}
\begin{table}[!htbp]
\caption{Exchange-level return proxies at the New York close in Study B. Root mean squared error in basis points by test window and number of training days. $^*$The 95\% interval for the squared-error comparison with replay excludes zero.}\label{tab:funds}
\centering\small
\input{tab/returns}
\end{table}

%% file: tab/study_a_short.tex
\begin{tabular}{@{}lrrrrrr@{}}
\toprule
 & Static & kriging & GPBoost & Masked & TabPFN & Own only\\
\midrule
PEMS03 & $-50.0$$^*$ & $-8.2$$^*$ & $-21.3$$^*$ & $-11.5$$^*$ & $-0.8$ & $-5.1$$^*$\\
PEMS04 & $-22.3$$^*$ & $-4.9$$^*$ & $-20.7$$^*$ & $-14.7$$^*$ & $+2.8$$^*$ & $+1.5$$^*$\\
PEMS08 & $-7.4$$^*$ & $-6.0$$^*$ & $-35.2$$^*$ & $-2.1$$^*$ & $+1.1$ & $-2.8$$^*$\\
LOS-LOOP & $-92.3$$^*$ & $-23.9$$^*$ & $-54.6$$^*$ & $-46.3$$^*$ & $-44.8$$^*$ & $-17.9$$^*$\\
Metro HZ & $-74.0$$^*$ & $-6.2$$^*$ & $-20.2$$^*$ & $-30.1$$^*$ & $-1.5$ & $-2.4$$^*$\\
Homes (Ideal) & $-1.4$$^*$ & $-4.1$$^*$ & $-9.6$$^*$ & $-1.3$$^*$ & $+0.9$ & $-0.3$\\
GEFCom12 load & $-73.5$$^*$ & $-36.9$$^*$ & $-43.9$$^*$ & $-64.1$$^*$ & $+5.7$ & $-9.6$$^*$\\
ILINet & $-24.7$$^*$ & $-4.3$$^*$ & $-31.7$$^*$ & $-0.6$ & $+4.2$$^*$ & $-3.3$$^*$\\
Flu labs & $-29.8$$^*$ & $-15.9$$^*$ & $-32.3$$^*$ & $-33.5$$^*$ & $-1.2$ & $-4.3$$^*$\\
Azure VMs & $-1.0$ & $-9.1$$^*$ & $-14.5$$^*$ & $-0.3$ & $-1.6$ & $+0.3$\\
Borg & $-57.1$$^*$ & $-5.2$$^*$ & $-14.8$$^*$ & $-10.2$$^*$ & $+6.3$$^*$ & $-8.7$$^*$\\
CMIP6 temp. & $-39.4$$^*$ & $+1.3$ & $-15.0$$^*$ & $-8.7$$^*$ & $+2.7$ & $-1.7$$^*$\\
CMIP6 wind & $-20.9$$^*$ & $-11.7$$^*$ & $-21.9$$^*$ & $-8.0$$^*$ & $-18.8$$^*$ & $-2.9$$^*$\\
Counties & $-14.2$$^*$ & $+0.6$ & $-1.4$ & $-1.9$ & $+2.1$ & $-1.2$$^*$\\
Tourism & $-16.4$$^*$ & $-7.2$$^*$ & $-12.5$$^*$ & $-6.8$$^*$ & $-3.2$$^*$ & $-1.0$\\
FRED-MD & $-24.7$$^*$ & $-13.4$$^*$ & $-33.3$$^*$ & $-17.0$$^*$ & $-2.2$ & $-7.9$$^*$\\
US revenue & $-6.8$$^*$ & $-1.6$$^*$ & $-1.3$ & $-2.8$$^*$ & $-0.1$ & $-1.0$$^*$\\
US assets & $-4.1$$^*$ & $-0.7$$^*$ & $-0.9$$^*$ & $-0.6$$^*$ & $-1.8$$^*$ & $+0.5$$^*$\\
\bottomrule
\end{tabular}

%% file: tab/study_a_full.tex
\begin{tabular}{@{}lrrrrr@{}}
\toprule
 & Static & kriging & GPBoost & Masked & Own only\\
\midrule
PEMS03 & $-52.4$$^*$ & $-13.9$$^*$ & $-43.5$$^*$ & $-16.6$$^*$ & $-1.5$$^*$\\
PEMS04 & $-25.6$$^*$ & $-8.6$$^*$ & $-10.2$$^*$ & $-10.7$$^*$ & $-0.8$$^*$\\
PEMS08 & $-10.2$$^*$ & $-9.0$$^*$ & $-9.8$$^*$ & $-5.4$$^*$ & $-1.0$$^*$\\
LOS-LOOP & $-83.6$$^*$ & $-23.6$$^*$ & $-42.0$$^*$ & $-11.3$$^*$ & $+0.3$\\
Metro HZ & $-9.7$$^*$ & $-4.0$$^*$ & $-9.5$$^*$ & $-3.7$$^*$ & $-0.8$\\
Homes (Ideal) & $-0.4$ & $-1.7$$^*$ & $-1.7$$^*$ & $-0.4$ & $-0.3$$^*$\\
GEFCom12 load & $-17.6$$^*$ & $-11.9$$^*$ & $-46.9$$^*$ & $-6.6$$^*$ & $-1.4$$^*$\\
ILINet & $-14.1$$^*$ & $-5.0$$^*$ & $-10.0$$^*$ & $-4.4$$^*$ & $-1.2$$^*$\\
Flu labs & $-17.1$$^*$ & $-20.0$$^*$ & $-25.9$$^*$ & $-2.6$ & $-2.3$$^*$\\
Azure VMs & $-0.4$ & $-4.2$$^*$ & $-1.6$$^*$ & $-0.3$ & $+0.1$\\
Borg & $-54.6$$^*$ & $-6.2$$^*$ & $-5.0$$^*$ & $-5.8$$^*$ & $-1.2$\\
CMIP6 temp. & $-31.7$$^*$ & $-20.7$$^*$ & $-17.7$$^*$ & $-15.2$$^*$ & $-0.5$$^*$\\
CMIP6 wind & $-32.5$$^*$ & $-23.9$$^*$ & $-23.0$$^*$ & $-20.7$$^*$ & $-1.2$$^*$\\
Counties & $-15.1$$^*$ & $-0.9$ & $-1.8$ & $-1.0$ & $-2.3$$^*$\\
Tourism & $-18.7$$^*$ & $-9.8$$^*$ & $-12.7$$^*$ & $-10.9$$^*$ & $-0.7$$^*$\\
FRED-MD & $-21.2$$^*$ & $-17.1$$^*$ & $-19.4$$^*$ & $-14.1$$^*$ & $-2.4$$^*$\\
US revenue & $-4.8$$^*$ & $-1.4$$^*$ & $-2.8$$^*$ & $-1.4$$^*$ & $-0.4$$^*$\\
US assets & $-3.4$$^*$ & $-0.8$$^*$ & $-1.2$$^*$ & $-1.1$$^*$ & $0.0$\\
\bottomrule
\end{tabular}

%% file: tab/study_b_short.tex
\begin{tabular}{@{}lrrrrrr@{}}
\toprule
 & Kriging & GPBoost & Masked & TabPFN & TabPFN + start & No Step 5\\
\midrule
World stocks 2024--26 & $+0.6$ & $-3.4$ & $-7.4$$^*$ & $-8.1$$^*$ & $-2.3$ & $-2.0$\\
World stocks 2007--09 & $-0.2$ & $-0.8$ & $-1.8$ & $-5.4$ & $-5.0$$^*$ & $+1.4$\\
Gross profit & $+0.5$ & $-3.6$$^*$ & $-0.1$ & $+0.5$ & $-0.6$$^*$ & $-1.0$$^*$\\
Cash & $-0.5$ & -- & $-0.4$ & $-0.7$$^*$ & $-1.1$$^*$ & $+0.2$\\
Inventory & $-1.0$$^*$ & $-2.3$$^*$ & $-1.1$$^*$ & $-1.6$$^*$ & $-0.6$$^*$ & $+0.1$\\
Receivables & $-3.1$$^*$ & $-2.9$$^*$ & $-3.6$$^*$ & $-2.7$$^*$ & $-0.8$$^*$ & $0.0$\\
PEMS07 flow & $-8.4$$^*$ & $-27.7$$^*$ & $-7.5$$^*$ & $-4.3$$^*$ & $-2.5$$^*$ & $-1.3$$^*$\\
Homes (load) & $-3.1$$^*$ & $-11.4$$^*$ & $-0.2$ & $+1.0$ & $-1.7$$^*$ & $-0.4$\\
ERA5 humidity & $-12.0$$^*$ & $-22.3$$^*$ & $-4.9$$^*$ & $-1.5$ & $-1.7$$^*$ & $-2.5$$^*$\\
GHCN minima & $-10.2$$^*$ & $-21.7$$^*$ & $-18.5$$^*$ & $-8.2$$^*$ & $-1.0$$^*$ & $-1.1$$^*$\\
Hospital & $-2.3$$^*$ & $-3.1$$^*$ & $-1.8$$^*$ & $-2.9$$^*$ & $-1.5$$^*$ & $+0.4$$^*$\\
Counties, COVID & $-5.1$$^*$ & $-7.6$$^*$ & $-5.1$$^*$ & $-4.7$$^*$ & $-0.5$ & $-1.9$$^*$\\
Wikipedia 2020 & $-0.5$$^*$ & $-5.8$$^*$ & $-1.2$$^*$ & $-0.9$$^*$ & $-0.7$$^*$ & $-0.7$$^*$\\
\bottomrule
\end{tabular}

%% file: tab/study_b_full.tex
\begin{tabular}{@{}lrrrrr@{}}
\toprule
 & Kriging & Masked & TabPFN & TabPFN + start & No Step 5\\
\midrule
World stocks 2024--26 & $-1.5$ & $-2.3$ & $-4.0$$^*$ & $-1.0$ & $-0.2$\\
World stocks 2007--09 & $-2.0$ & $+0.8$ & $-5.4$$^*$ & $-2.0$$^*$ & $+1.0$$^*$\\
Gross profit & $-0.8$$^*$ & $-1.6$$^*$ & $-1.4$$^*$ & $-0.2$ & $-0.9$$^*$\\
Cash & $-0.4$ & $-0.1$ & $-0.5$ & $-0.9$$^*$ & $+0.2$$^*$\\
Inventory & $-0.9$$^*$ & $-1.3$$^*$ & $-1.6$$^*$ & $-0.9$$^*$ & $+0.2$$^*$\\
Receivables & $-2.1$$^*$ & $-2.2$$^*$ & $-2.3$$^*$ & $-0.8$$^*$ & $+0.2$\\
PEMS07 flow & $-18.0$$^*$ & $-14.1$$^*$ & $-17.8$$^*$ & $-5.9$$^*$ & $+0.2$\\
Homes (load) & $0.0$ & $+0.5$$^*$ & $-0.9$ & $-2.2$$^*$ & $+0.6$$^*$\\
ERA5 humidity & $-6.4$$^*$ & $-6.0$$^*$ & $-6.0$$^*$ & $-5.0$$^*$ & $+1.0$\\
GHCN minima & $-24.5$$^*$ & $-27.2$$^*$ & $-32.4$$^*$ & $-4.8$$^*$ & $0.0$\\
Hospital & $-1.8$$^*$ & $-1.6$$^*$ & $-2.8$$^*$ & $-0.6$$^*$ & $0.0$\\
Counties, COVID & $-7.9$$^*$ & $-11.6$$^*$ & $-7.2$$^*$ & $-5.8$$^*$ & $+0.8$$^*$\\
Wikipedia 2020 & $-0.5$$^*$ & $-0.2$ & $-0.4$$^*$ & $-1.0$$^*$ & $0.0$\\
\bottomrule
\end{tabular}

%% file: tab/returns.tex
\begin{tabular}{@{}lrrrr@{}}
\toprule
 & 2024--26, 20 & 2024--26, all & 2007--09, 20 & 2007--09, all\\
\midrule
price left unchanged & $159.8$ & $159.8$ & $255.0$ & $255.0$\\
regression stock by stock & $163.7$ & $152.0$ & $267.5$ & $265.5$\\
LightGBM + kriging & $150.8$ & $150.4$ & $277.8$ & $284.7$$^*$\\
masked features & $173.1$$^*$ & $152.2$ & $258.3$ & $258.1$\\
TabPFN & $175.4$$^*$ & $154.1$ & $266.9$ & $272.1$\\
ours without Step 5 & $154.8$ & $144.2$ & $275.3$ & $268.0$\\
ours & $154.6$ & $145.7$ & $278.3$ & $270.2$\\
\bottomrule
\end{tabular}

%% file: tab/earnings.tex
\begin{table}[!htbp]
\caption{US earnings surprises. $R^2$ is in percent. $\Delta$ is the percentage change in squared error for target replays relative to each comparator, with a 95\% interval over quarters. Q is the share of quarters favoring replay.}\label{tab:season}
\centering\small\setlength{\tabcolsep}{3.5pt}
\begin{tabular}{lrlr}\toprule
\multicolumn{4}{l}{\textit{United States, 104,056 reports, 35 quarters}}\\
 & $R^2$ & $\Delta$ & Q\\\midrule
Static & 27.1 & $-8.1\;[-10.9,-5.5]$ & 100\%\\
Static + timing & 27.1 & $-8.1\;[-10.8,-5.6]$ & 100\%\\
Period effect & 28.9 & $-5.7\;[-7.2,-4.1]$ & 100\%\\
Kriging & 31.3 & $-2.5\;[-3.3,-1.7]$ & 100\%\\
Single filter & 32.5 & $-0.7\;[-0.9,-0.5]$ & 94\%\\
Masked features & 30.8 & $-3.1\;[-4.2,-1.9]$ & 89\%\\
\textbf{Own replays} & 33.0 &  & \\
\bottomrule
\end{tabular}
\end{table}

%% file: tab/financial_panels.tex
\begin{tabular}{@{}lrcrc@{}}
\toprule
& \multicolumn{2}{c}{20 past periods} & \multicolumn{2}{c}{Full history}\\
\cmidrule(lr){2-3}\cmidrule(l){4-5}
Model & Change (\%) [95\% CI] & w/t/l & Change (\%) [95\% CI] & w/t/l\\
\midrule
TabPFN v2 & $-2.7$ $[-4.3, -1.4]$ & 7/1/0 & $-2.0$ $[-3.0, -1.3]$ & 8/0/0\\
TabPFN-3 & $-1.4$ $[-2.5, -0.6]$ & 6/2/0 & $-1.4$ $[-2.1, -0.7]$ & 5/3/0\\
TabICLv2 & $-1.5$ $[-2.1, -1.0]$ & 5/3/0 & $-1.6$ $[-2.3, -0.9]$ & 6/2/0\\
TabPFN-3.5 & $-1.3$ $[-2.4, -0.6]$ & 5/3/0 & $-0.8$ $[-1.2, -0.5]$ & 4/4/0\\
\bottomrule
\end{tabular}

%% file: tab/foundation_models.tex
\begin{tabular}{@{}lrcrcrcrc@{}}
\toprule
& \multicolumn{4}{c}{Study A, 18 panels, Steps 1--4} & \multicolumn{4}{c}{Study B, 13 panels, all steps}\\
\cmidrule(lr){2-5}\cmidrule(l){6-9}
& \multicolumn{2}{c}{20 past periods} & \multicolumn{2}{c}{full history} & \multicolumn{2}{c}{20 past periods} & \multicolumn{2}{c}{full history}\\
& \% & w/t/l & \% & w/t/l & \% & w/t/l & \% & w/t/l\\
\midrule
\multicolumn{9}{@{}l}{\emph{Study-specific method vs.}}\\
TabPFN-3.5 & $+8.2$ {\scriptsize[+2.1, +19.3]} & 1/6/11 & $-2.8$ {\scriptsize[-8.4, +1.3]} & 8/7/3 & $+0.2$ {\scriptsize[-1.3, +3.1]} & 1/9/3 & $-3.2$ {\scriptsize[-9.4, -0.6]} & 7/5/1\\
TabPFN-3 & $+2.8$ {\scriptsize[-2.3, +11.1]} & 3/6/9 & $-6.6$ {\scriptsize[-13.8, -1.1]} & 10/5/3 & $-1.2$ {\scriptsize[-3.0, +0.7]} & 7/3/3 & $-4.4$ {\scriptsize[-11.7, -1.2]} & 9/4/0\\
TabICLv2 & $+5.6$ {\scriptsize[+0.2, +12.1]} & 1/9/8 & $-4.7$ {\scriptsize[-10.4, -0.3]} & 11/5/2 & $-1.0$ {\scriptsize[-2.3, +0.8]} & 4/7/2 & $-4.7$ {\scriptsize[-11.5, -1.5]} & 11/2/0\\
TabPFN-3.5 + start & -- & -- & -- & -- & $+1.2$ {\scriptsize[+0.3, +3.3]} & 0/5/8 & $-0.9$ {\scriptsize[-2.3, 0.0]} & 4/8/1\\
TabICLv2 + start & -- & -- & -- & -- & $-1.2$ {\scriptsize[-3.0, -0.1]} & 6/7/0 & $-1.6$ {\scriptsize[-3.2, -0.8]} & 7/6/0\\
\midrule
\multicolumn{9}{@{}l}{\emph{Our method without Step 5 against}}\\
TabPFN-3.5 & -- & -- & -- & -- & $+0.9$ {\scriptsize[-0.8, +4.3]} & 0/8/5 & $-3.5$ {\scriptsize[-9.6, -0.7]} & 8/4/1\\
TabPFN-3 & -- & -- & -- & -- & $-0.5$ {\scriptsize[-2.0, +1.4]} & 6/4/3 & $-4.7$ {\scriptsize[-11.9, -1.3]} & 8/4/1\\
TabICLv2 & -- & -- & -- & -- & $-0.3$ {\scriptsize[-1.3, +1.7]} & 4/5/4 & $-4.9$ {\scriptsize[-11.7, -1.7]} & 12/1/0\\
TabPFN-3.5 + start & -- & -- & -- & -- & $+1.9$ {\scriptsize[+0.6, +4.4]} & 0/5/8 & $-1.1$ {\scriptsize[-2.6, -0.2]} & 6/6/1\\
TabICLv2 + start & -- & -- & -- & -- & $-0.5$ {\scriptsize[-2.0, +0.6]} & 3/9/1 & $-1.9$ {\scriptsize[-3.5, -1.0]} & 9/4/0\\
\midrule
\multicolumn{9}{@{}l}{\emph{Rival against TabPFN v2 with 700 rows}}\\
TabPFN-3.5 & $-11.0$ {\scriptsize[-21.0, -3.5]} & 12/6/0 & $-6.8$ {\scriptsize[-11.1, -2.9]} & 12/6/0 & $-3.3$ {\scriptsize[-6.3, -1.4]} & 9/3/1 & $-3.7$ {\scriptsize[-8.7, -1.4]} & 10/3/0\\
TabPFN-3 & $-6.3$ {\scriptsize[-12.9, -1.0]} & 9/9/0 & $-3.0$ {\scriptsize[-5.2, -0.9]} & 7/11/0 & $-1.9$ {\scriptsize[-3.5, -0.1]} & 9/3/1 & $-2.5$ {\scriptsize[-6.5, -0.8]} & 5/8/0\\
TabICLv2 & $-8.8$ {\scriptsize[-18.0, -2.6]} & 9/9/0 & $-4.9$ {\scriptsize[-8.9, -1.7]} & 9/9/0 & $-2.1$ {\scriptsize[-3.7, -0.6]} & 7/5/1 & $-2.3$ {\scriptsize[-6.6, -0.5]} & 4/9/0\\
\midrule
\multicolumn{9}{@{}l}{\emph{Rival against LightGBM + kriging}}\\
TabPFN-3.5 & $-16.1$ {\scriptsize[-28.5, -7.4]} & 15/3/0 & $-7.9$ {\scriptsize[-12.6, -3.3]} & 14/4/0 & $-3.7$ {\scriptsize[-9.4, -0.6]} & 10/2/1 & $-2.3$ {\scriptsize[-5.3, -0.7]} & 7/6/0\\
TabPFN-3 & $-11.7$ {\scriptsize[-22.7, -4.9]} & 15/3/0 & $-4.0$ {\scriptsize[-8.6, +1.2]} & 10/6/2 & $-2.4$ {\scriptsize[-6.4, -0.2]} & 9/3/1 & $-1.0$ {\scriptsize[-3.0, 0.0]} & 5/7/1\\
TabICLv2 & $-14.0$ {\scriptsize[-24.0, -5.9]} & 15/3/0 & $-5.9$ {\scriptsize[-10.4, -1.7]} & 11/6/1 & $-2.6$ {\scriptsize[-7.1, -0.2]} & 8/4/1 & $-0.8$ {\scriptsize[-3.1, +0.4]} & 3/9/1\\
\bottomrule
\end{tabular}

%% file: tab/matched_models.tex
\begin{tabular}{@{}lrcrc@{}}
\toprule
& \multicolumn{2}{c}{20 past periods} & \multicolumn{2}{c}{full history}\\
& \% & w/t/l & \% & w/t/l\\
\midrule
\multicolumn{5}{@{}l}{\emph{Replay boosting vs. the same standalone model}}\\
TabPFN v2 & $-5.8$ {\scriptsize[-11.1, -2.4]} & 26/5/0 & $-8.1$ {\scriptsize[-14.7, -3.1]} & 30/0/1\\
TabPFN-3 & $-2.7$ {\scriptsize[-5.0, -0.9]} & 19/12/0 & $-6.0$ {\scriptsize[-11.1, -2.2]} & 24/6/1\\
TabICLv2 & $-1.9$ {\scriptsize[-3.8, -0.7]} & 16/15/0 & $-5.2$ {\scriptsize[-9.4, -2.1]} & 27/3/1\\
TabPFN-3.5 & $-1.7$ {\scriptsize[-3.1, -0.6]} & 13/18/0 & $-4.1$ {\scriptsize[-7.8, -1.4]} & 20/10/1\\
\midrule
\multicolumn{5}{@{}l}{\emph{Replay boosting vs. the same model with a calibrated coefficient}}\\
TabPFN v2 & $-5.1$ {\scriptsize[-10.4, -2.0]} & 23/8/0 & $-7.8$ {\scriptsize[-14.5, -2.7]} & 28/2/1\\
TabPFN-3 & $-2.6$ {\scriptsize[-4.4, -1.1]} & 16/15/0 & $-5.8$ {\scriptsize[-10.7, -2.0]} & 22/8/1\\
TabICLv2 & $-2.0$ {\scriptsize[-3.5, -0.8]} & 18/13/0 & $-5.0$ {\scriptsize[-9.2, -1.8]} & 26/4/1\\
TabPFN-3.5 & $-1.4$ {\scriptsize[-2.6, -0.5]} & 11/20/0 & $-3.9$ {\scriptsize[-7.6, -1.2]} & 19/11/1\\
\midrule
\multicolumn{5}{@{}l}{\emph{Replay boosting vs. LightGBM + kriging}}\\
TabPFN v2 & $-9.2$ {\scriptsize[-16.7, -4.1]} & 27/4/0 & $-8.1$ {\scriptsize[-13.1, -3.5]} & 27/4/0\\
TabPFN-3 & $-10.5$ {\scriptsize[-18.4, -5.0]} & 29/2/0 & $-8.6$ {\scriptsize[-13.8, -3.8]} & 29/2/0\\
TabICLv2 & $-11.2$ {\scriptsize[-19.3, -5.1]} & 28/3/0 & $-8.9$ {\scriptsize[-14.2, -3.9]} & 28/3/0\\
TabPFN-3.5 & $-12.6$ {\scriptsize[-22.3, -5.8]} & 29/2/0 & $-9.4$ {\scriptsize[-14.9, -4.3]} & 29/2/0\\
\midrule
\multicolumn{5}{@{}l}{\emph{Replay boosting vs. replay boosting without a foundation model}}\\
TabPFN v2 & $-2.1$ {\scriptsize[-4.9, -0.7]} & 17/12/2 & $+0.4$ {\scriptsize[-0.6, +1.9]} & 3/23/5\\
TabPFN-3 & $-3.4$ {\scriptsize[-6.8, -1.6]} & 21/9/1 & $-0.2$ {\scriptsize[-1.3, +1.3]} & 6/23/2\\
TabICLv2 & $-4.2$ {\scriptsize[-7.5, -1.9]} & 22/9/0 & $-0.4$ {\scriptsize[-1.6, +0.8]} & 7/23/1\\
TabPFN-3.5 & $-5.8$ {\scriptsize[-11.1, -2.5]} & 27/4/0 & $-1.0$ {\scriptsize[-2.4, +0.4]} & 12/18/1\\
\midrule
\multicolumn{5}{@{}l}{\emph{Replay boosting with fixed coefficients $(1,1,1,1/2)$ vs. the standalone model}}\\
TabPFN v2 & $-4.7$ {\scriptsize[-8.8, -2.0]} & 21/10/0 & $-6.8$ {\scriptsize[-12.2, -2.7]} & 30/0/1\\
TabPFN-3 & $-2.1$ {\scriptsize[-4.3, -0.2]} & 17/13/1 & $-5.1$ {\scriptsize[-9.5, -1.9]} & 24/6/1\\
TabICLv2 & $-1.2$ {\scriptsize[-2.9, -0.1]} & 15/14/2 & $-4.6$ {\scriptsize[-8.1, -1.9]} & 26/4/1\\
TabPFN-3.5 & $-0.5$ {\scriptsize[-2.2, +1.7]} & 12/15/4 & $-3.6$ {\scriptsize[-6.8, -1.2]} & 22/8/1\\
\bottomrule
\end{tabular}

%% file: tab/matched_by_panel.tex
\begin{tabular}{@{}lrrrrrrrr@{}}
\toprule
 & \multicolumn{4}{c}{20 past periods} & \multicolumn{4}{c}{full history}\\
\cmidrule(lr){2-5}\cmidrule(l){6-9}
 & v2 & 3 & 3.5 & TabICLv2 & v2 & 3 & 3.5 & TabICLv2\\
\midrule
PEMS03 & $-4.2$$^*$ & $-2.0$$^*$ & $0.0$ & $-1.0$ & $-15.8$$^*$ & $-14.5$$^*$ & $-8.1$$^*$ & $-10.8$$^*$\\
PEMS04 & $-3.1$$^*$ & $-1.9$$^*$ & $+0.5$ & $-0.7$ & $-6.2$$^*$ & $-4.9$$^*$ & $-3.3$$^*$ & $-4.7$$^*$\\
PEMS08 & $-1.7$$^*$ & $-2.7$$^*$ & $-4.3$$^*$ & $-1.7$$^*$ & $-7.6$$^*$ & $-5.3$$^*$ & $-4.3$$^*$ & $-5.1$$^*$\\
LOS-LOOP & $-44.1$$^*$ & $-14.7$$^*$ & $-1.0$ & $-1.2$ & $-21.1$$^*$ & $-9.5$$^*$ & $-4.4$ & $-8.4$$^*$\\
Metro HZ & $-3.3$$^*$ & $-1.8$ & $-2.2$ & $-3.7$$^*$ & $-2.1$$^*$ & $-1.7$$^*$ & $-1.3$ & $-1.8$$^*$\\
Homes (Ideal) & $-0.2$ & $+0.1$ & $-0.1$ & $-0.3$ & $-0.7$$^*$ & $-0.1$ & $-0.3$ & $-0.9$$^*$\\
GEFCom12 load & $-23.3$$^*$ & $+1.1$ & $-1.5$ & $-2.4$ & $-12.8$$^*$ & $-13.2$$^*$ & $-10.3$$^*$ & $-10.5$$^*$\\
ILINet & $-2.1$$^*$ & $-3.3$$^*$ & $-5.3$$^*$ & $-3.0$$^*$ & $-3.3$$^*$ & $-2.0$$^*$ & $-0.7$ & $-2.1$$^*$\\
Flu labs & $-3.5$ & $-5.7$ & $-1.6$ & $+1.9$ & $-5.3$$^*$ & $-4.6$ & $-1.6$ & $-1.0$\\
Azure VMs & $-2.3$$^*$ & $-3.2$$^*$ & $-1.6$$^*$ & $-2.4$$^*$ & $-2.6$$^*$ & $-1.4$$^*$ & $-2.1$$^*$ & $-3.5$$^*$\\
Borg & $-1.2$$^*$ & $-0.1$ & $+0.1$ & $+0.1$ & $-3.8$$^*$ & $-0.8$$^*$ & $-0.2$ & $-0.6$$^*$\\
CMIP6 temp. & $-8.2$$^*$ & $-8.7$$^*$ & $-5.0$$^*$ & $-4.9$$^*$ & $-26.3$$^*$ & $-19.4$$^*$ & $-9.0$$^*$ & $-9.8$$^*$\\
CMIP6 wind & $-16.3$$^*$ & $-12.3$$^*$ & $-8.2$$^*$ & $-12.2$$^*$ & $-28.0$$^*$ & $-25.3$$^*$ & $-19.1$$^*$ & $-22.2$$^*$\\
Counties & $-0.2$ & $+0.6$ & $+1.0$ & $+0.4$ & $+1.0$$^*$ & $+0.8$$^*$ & $+1.1$$^*$ & $+1.0$$^*$\\
Tourism & $-3.4$$^*$ & $-0.4$ & $+0.2$ & $-0.6$ & $-9.9$$^*$ & $-7.6$$^*$ & $-5.3$$^*$ & $-7.0$$^*$\\
FRED-MD & $-4.7$$^*$ & $-0.5$ & $-0.9$ & $-0.1$ & $-11.0$$^*$ & $-9.4$$^*$ & $-6.1$$^*$ & $-8.3$$^*$\\
US revenue & $-1.9$$^*$ & $-1.5$$^*$ & $-1.1$$^*$ & $-1.6$$^*$ & $-1.5$$^*$ & $-0.6$ & $-0.3$ & $-0.7$\\
US assets & $-1.7$$^*$ & $-0.5$$^*$ & $-0.2$ & $-0.7$$^*$ & $-1.5$$^*$ & $-1.1$$^*$ & $-0.6$$^*$ & $-1.3$$^*$\\
\midrule
World stocks 2024--26 & $-6.7$$^*$ & $-0.8$ & $-1.8$ & $-2.6$ & $-3.4$$^*$ & $-3.4$$^*$ & $-0.8$ & $-3.5$$^*$\\
World stocks 2007--09 & $-5.6$$^*$ & $-4.9$$^*$ & $-4.7$$^*$ & $-2.9$ & $-4.6$$^*$ & $-1.9$ & $-1.5$ & $-2.9$$^*$\\
Gross profit & $-0.6$ & $0.0$ & $-0.2$ & $-0.4$ & $-0.9$$^*$ & $-0.1$ & $-0.1$ & $-0.3$\\
Cash & $-1.1$$^*$ & $-0.8$$^*$ & $-0.7$$^*$ & $-0.9$$^*$ & $-0.7$$^*$ & $-0.7$$^*$ & $-0.7$$^*$ & $-0.8$$^*$\\
Inventory & $-1.4$$^*$ & $-0.9$$^*$ & $-0.6$$^*$ & $-1.1$$^*$ & $-1.6$$^*$ & $-1.2$$^*$ & $-1.0$$^*$ & $-1.3$$^*$\\
Receivables & $-2.6$$^*$ & $-2.0$$^*$ & $-1.4$$^*$ & $-2.1$$^*$ & $-2.1$$^*$ & $-2.0$$^*$ & $-1.5$$^*$ & $-1.9$$^*$\\
PEMS07 flow & $-4.8$$^*$ & $-1.9$$^*$ & $-0.3$ & $-1.5$$^*$ & $-17.5$$^*$ & $-14.5$$^*$ & $-12.4$$^*$ & $-15.3$$^*$\\
Homes (load) & $0.0$ & $+0.3$ & $-0.1$ & $-0.1$ & $-1.3$$^*$ & $-0.3$ & $-0.8$$^*$ & $-1.6$$^*$\\
ERA5 humidity & $-1.6$$^*$ & $-4.4$$^*$ & $-3.3$$^*$ & $-4.2$$^*$ & $-5.8$$^*$ & $-5.5$$^*$ & $-3.8$$^*$ & $-5.4$$^*$\\
GHCN minima & $-9.1$$^*$ & $-6.3$$^*$ & $-5.0$$^*$ & $-5.7$$^*$ & $-31.3$$^*$ & $-20.7$$^*$ & $-18.0$$^*$ & $-19.8$$^*$\\
Hospital & $-2.9$$^*$ & $-1.7$$^*$ & $-1.2$$^*$ & $-1.9$$^*$ & $-2.4$$^*$ & $-1.9$$^*$ & $-1.6$$^*$ & $-2.0$$^*$\\
Counties, COVID & $-3.1$$^*$ & $-2.0$$^*$ & $-0.8$ & $-1.2$$^*$ & $-7.3$$^*$ & $-5.2$$^*$ & $-3.7$$^*$ & $-4.4$$^*$\\
Wikipedia 2020 & $-0.8$$^*$ & $-0.2$ & $0.0$ & $-0.3$ & $-0.5$$^*$ & $-0.3$$^*$ & $-0.3$$^*$ & $-0.5$$^*$\\
\bottomrule
\end{tabular}

%% file: tab/models_by_panel.tex
\begin{tabular}{@{}lrrrrrr@{}}
\toprule
 & \multicolumn{3}{c}{20 past periods} & \multicolumn{3}{c}{full history}\\
\cmidrule(lr){2-4}\cmidrule(l){5-7}
 & TabPFN-3.5 & TabPFN-3 & TabICLv2 & TabPFN-3.5 & TabPFN-3 & TabICLv2\\
\midrule
PEMS03 & $+8.6$$^*$ & $+3.2$$^*$ & $+5.5$$^*$ & $-5.9$$^*$ & $-14.1$$^*$ & $-9.5$$^*$\\
PEMS04 & $+13.1$$^*$ & $+5.1$$^*$ & $+8.6$$^*$ & $-2.6$ & $-5.3$$^*$ & $-4.8$$^*$\\
PEMS08 & $-2.6$ & $-0.1$ & $+1.0$ & $-4.7$$^*$ & $-6.2$$^*$ & $-5.6$$^*$\\
LOS-LOOP & $+24.3$$^*$ & $-11.0$$^*$ & $+20.4$$^*$ & $+4.0$ & $-4.7$ & $-2.9$\\
Metro HZ & $+0.6$ & $+0.7$ & $-2.1$ & $-0.1$ & $-1.0$ & $-1.3$\\
Homes (Ideal) & $+1.4$ & $+1.8$$^*$ & $+0.9$ & $-0.3$ & $-0.2$ & $-1.0$$^*$\\
GEFCom12 load & $+79.3$$^*$ & $+48.3$$^*$ & $+41.1$ & $-13.9$$^*$ & $-17.3$$^*$ & $-13.6$$^*$\\
ILINet & $+1.4$ & $+3.4$$^*$ & $+2.8$ & $+1.8$ & $-1.3$ & $-0.9$\\
Flu labs & $+8.2$ & $-4.0$ & $+13.5$ & $+7.4$ & $+1.3$ & $+6.1$\\
Azure VMs & $+1.6$ & $-2.1$$^*$ & $-0.5$ & $-2.3$$^*$ & $-1.6$$^*$ & $-3.9$$^*$\\
Borg & $+11.4$$^*$ & $+10.4$$^*$ & $+9.7$$^*$ & $+4.2$$^*$ & $+2.2$$^*$ & $+2.3$$^*$\\
CMIP6 temp. & $+8.8$$^*$ & $+2.8$ & $+7.0$$^*$ & $-8.6$$^*$ & $-20.4$$^*$ & $-9.6$$^*$\\
CMIP6 wind & $-7.8$$^*$ & $-13.5$$^*$ & $-13.5$$^*$ & $-24.0$$^*$ & $-31.9$$^*$ & $-27.6$$^*$\\
Counties & $+5.7$$^*$ & $+4.2$$^*$ & $+4.2$$^*$ & $+6.2$$^*$ & $+5.0$$^*$ & $+6.3$$^*$\\
Tourism & $+4.4$$^*$ & $+2.7$$^*$ & $+2.3$$^*$ & $-3.0$$^*$ & $-6.1$$^*$ & $-5.6$$^*$\\
FRED-MD & $+7.0$$^*$ & $+7.6$$^*$ & $+8.1$$^*$ & $-5.0$$^*$ & $-9.1$$^*$ & $-7.7$$^*$\\
US revenue & $+2.7$$^*$ & $+1.5$ & $+0.7$ & $+2.4$$^*$ & $+1.5$$^*$ & $+1.1$\\
US assets & $+1.2$$^*$ & $+0.3$ & $+0.3$ & $-0.2$ & $-1.1$$^*$ & $-1.2$$^*$\\
\midrule
World stocks 2024--26 & $-1.8$ & $+0.1$ & $-2.9$ & $-0.8$ & $-3.9$$^*$ & $-3.9$$^*$\\
World stocks 2007--09 & $-4.9$ & $-5.1$$^*$ & $-1.8$ & $-1.0$ & $-1.1$ & $-2.5$$^*$\\
Gross profit & $+2.7$$^*$ & $+2.5$$^*$ & $+1.5$$^*$ & $+0.8$$^*$ & $+0.6$ & $-0.1$\\
Cash & $0.0$ & $-0.4$ & $-0.5$ & $-0.5$$^*$ & $-0.6$$^*$ & $-0.6$$^*$\\
Inventory & $+0.2$ & $-0.7$$^*$ & $-0.9$ & $-0.7$$^*$ & $-1.1$$^*$ & $-1.2$$^*$\\
Receivables & $-0.3$ & $-1.8$$^*$ & $-2.0$$^*$ & $-1.3$$^*$ & $-2.1$$^*$ & $-1.9$$^*$\\
PEMS07 flow & $+8.0$$^*$ & $+0.6$ & $+2.0$ & $-12.1$$^*$ & $-14.6$$^*$ & $-15.5$$^*$\\
Homes (load) & $+1.3$ & $+2.3$$^*$ & $+1.8$$^*$ & $-0.4$ & $+0.3$ & $-1.4$$^*$\\
ERA5 humidity & $-3.5$$^*$ & $-5.7$$^*$ & $-4.5$$^*$ & $-2.8$$^*$ & $-5.0$$^*$ & $-5.2$$^*$\\
GHCN minima & $-1.0$ & $-3.9$$^*$ & $-3.3$$^*$ & $-18.0$$^*$ & $-21.0$$^*$ & $-20.1$$^*$\\
Hospital & $-0.3$ & $-1.1$$^*$ & $-1.5$$^*$ & $-1.5$$^*$ & $-2.1$$^*$ & $-2.0$$^*$\\
Counties, COVID & $+0.9$ & $-2.2$$^*$ & $-1.1$ & $-1.6$ & $-4.3$$^*$ & $-3.3$\\
Wikipedia 2020 & $+1.4$$^*$ & $+0.7$$^*$ & $+0.6$ & $-0.1$ & $-0.2$ & $-0.3$$^*$\\
\bottomrule
\end{tabular}

%% file: component_comparisons.tex
\clearpage
\section{What the Components Contribute}\label{app:components}
\paragraph{Does calibration explain the gain?}
We combine LightGBM plus kriging with each foundation model, either averaging their predictions or calibrating the mixture from equal initial weights using Step~6. Relative to the calibrated mixture, replay boosting reduces error with TabICLv2 by $1.73\%$ at 20 periods and $4.50\%$ at full history. With TabPFN-3.5 the reductions are $1.14\%$ and $3.85\%$ (\cref{tab:mixturecontrols}).

\begin{table}[!htbp]
\caption{Studies A and B, 31 panels. Both sides use the same foundation predictions. Negative changes favor the first method. We use 500 block resamples per panel and 5,000 pooled draws. Wins, ties and losses (w/t/l) count panels.}\label{tab:mixturecontrols}
\centering\small\setlength{\tabcolsep}{7pt}
\begin{tabular}{@{}lrcrc@{}}
\toprule
 & \multicolumn{2}{c}{20 past periods} & \multicolumn{2}{c}{Full history}\\
\cmidrule(lr){2-3}\cmidrule(l){4-5}
Foundation model & Change (\%) [95\% CI] & w/t/l & Change (\%) [95\% CI] & w/t/l\\
\midrule
\multicolumn{5}{@{}l}{\emph{Equal-weight mean of kriging and the foundation model vs. the foundation model alone}}\\
TabICLv2 & $+1.99 \,[-0.11,+4.92]$ & 4/17/10 & $-0.08 \,[-1.16,+1.26]$ & 12/16/3\\
TabPFN-3.5 & $+3.24 \,[+0.30,+8.99]$ & 2/12/17 & $+0.86 \,[-0.38,+2.43]$ & 5/14/12\\
\midrule
\multicolumn{5}{@{}l}{\emph{Calibrated kriging mixture vs. the foundation model alone}}\\
TabICLv2 & $-0.20 \,[-1.06,+0.87]$ & 6/24/1 & $-0.79 \,[-1.63,-0.10]$ & 12/18/1\\
TabPFN-3.5 & $-0.55 \,[-1.24,+0.11]$ & 5/20/6 & $-0.25 \,[-1.06,+0.22]$ & 3/26/2\\
\midrule
\multicolumn{5}{@{}l}{\emph{Replay boosting vs. the calibrated kriging mixture}}\\
TabICLv2 & $-1.73 \,[-3.15,-0.78]$ & 19/12/0 & $-4.50 \,[-8.53,-1.43]$ & 24/7/0\\
TabPFN-3.5 & $-1.14 \,[-2.44,-0.21]$ & 13/18/0 & $-3.85 \,[-7.62,-1.18]$ & 22/9/0\\
\midrule
\multicolumn{5}{@{}l}{\emph{Replay boosting vs. the calibrated mixture of the adaptive filter and the foundation model}}\\
TabICLv2 & $-0.92 \,[-2.07,-0.28]$ & 6/25/0 & $-0.89 \,[-1.92,-0.01]$ & 13/17/1\\
TabPFN-3.5 & $-0.82 \,[-1.82,-0.20]$ & 6/25/0 & $-0.79 \,[-1.65,-0.05]$ & 12/18/1\\
\bottomrule
\end{tabular}
\end{table}

\paragraph{What do the replay corrections add?}
With the same adaptive filter, foundation predictions and calibration procedure, the replay corrections lower pooled error by $0.79$--$0.92\%$ (\cref{tab:mixturecontrols}). In Study A, borrowing improves the filter on 13 of 18 panels at 20 periods, with five ties. In Study B, calibrated replay without Step~5 reduces error relative to TabPFN v2 by $2.4\%$ $[0.4,3.9]$ at 20 periods and $7.1\%$ $[2.4,17.4]$ at full history.

\paragraph{Training length.}
With full histories, calibrated replay without Step~5 outperforms both standalone models (\cref{tab:historycontrols}). At 20 periods, adding TabICLv2 yields 17 wins and 11 ties. For the complete TabICLv2 model, learning coefficients instead of fixing them at their prior values yields 15 wins at 20 periods and 18 at full history, with no losses.

\begin{table}[!htbp]
\caption{Main study, 28 panels. The first two rows omit Step~5 and retain Step~6. The remaining rows use the same neural process as the comparator. We use the main study's resampling counts (\cref{app:set}).}\label{tab:historycontrols}
\centering\small\setlength{\tabcolsep}{6pt}
\begin{tabular}{@{}lrcrc@{}}
\toprule
 & \multicolumn{2}{c}{20 past periods} & \multicolumn{2}{c}{Full history}\\
\cmidrule(lr){2-3}\cmidrule(l){4-5}
Comparison & Change (\%) [95\% CI] & w/t/l & Change (\%) [95\% CI] & w/t/l\\
\midrule
Without Step 5 vs. TabICLv2 & $+2.91 \,[-1.57,+13.47]$ & 5/13/10 & $-6.32 \,[-13.43,-1.90]$ & 19/9/0\\
Without Step 5 vs. TabPFN-3.5 & $+4.78 \,[-0.62,+17.66]$ & 4/10/14 & $-4.73 \,[-11.45,-0.13]$ & 16/10/2\\
\midrule
\multicolumn{5}{@{}l}{\emph{Each predictor below vs. the panel-trained neural process}}\\
TabICLv2 alone & $-28.49 \,[-48.94,-12.14]$ & 21/7/0 & $+2.15 \,[-2.34,+5.61]$ & 5/9/14\\
Replay boosting with TabICLv2 & $-29.95 \,[-49.95,-13.69]$ & 24/4/0 & $-4.62 \,[-10.69,-0.46]$ & 14/8/6\\
TabPFN-3.5 alone & $-29.76 \,[-50.86,-12.76]$ & 24/4/0 & $+0.47 \,[-4.01,+3.53]$ & 8/11/9\\
Replay boosting with TabPFN-3.5 & $-30.92 \,[-51.57,-14.04]$ & 26/2/0 & $-5.14 \,[-11.39,-0.83]$ & 15/11/2\\
\bottomrule
\end{tabular}
\end{table}

\paragraph{A neural process as an additional component.}
In an exploratory analysis of the same 28 panels, Step~6 starts with weights of $1/2$ for the combined update from Steps~1--4 and $1/4$ each for TabICLv2 and the neural process. We use the zeroed-component convention in \cref{app:main}. Adding the neural process to replay boosting with TabICLv2 reduces full-history error by $1.0\%$ $[0.4,1.6]$ both overall and in finance. At 20 periods it raises error by $1.4\%$ $[0.4,3.0]$. With full histories the combination reduces error relative to the neural process alone by $5.7\%$ $[1.5,11.8]$, with 17 wins, ten ties and one loss.